\documentclass[lettersize,journal]{IEEEtran}
\usepackage{amsmath,amsfonts}
\usepackage[ruled,vlined]{algorithm2e}
\usepackage{array}
\usepackage[caption=false,font=normalsize,labelfont=sf,textfont=sf]{subfig}
\usepackage{textcomp}
\usepackage{stfloats}
\usepackage{url}
\usepackage{verbatim}
\usepackage{graphicx}
\usepackage{cite}
\usepackage{cite}
\usepackage{amsmath,amssymb,amsfonts}
\usepackage{xcolor}
\usepackage{bbm}
\usepackage{dsfont}
\usepackage{booktabs}
\usepackage{multirow}
\usepackage{makecell}
\usepackage{pifont}
\newcommand{\cmark}{\ding{51}}
\newcommand{\xmark}{\ding{55}}
\usepackage{wrapfig}
\usepackage{hyperref}
\usepackage{orcidlink}
\usepackage{soul}

\begin{document}

\title{Learning Optimal Transfer Paths for {Gradual Domain Adaptation} via Reinforcement Learning}

% \author{%
%   \IEEEauthorblockN{%
%     Hanbing Liu, 
%     Huaze Tang,
%     Yansong Du,
%     Xun Guan,~\IEEEmembership{Member,~IEEE},
%     Yang Cao,~\IEEEmembership{Member,~IEEE},
%     Xuan Zhang, \\
%     Yang Li\IEEEauthorrefmark{2},~\IEEEmembership{Member,~IEEE},
%     Jian Song,~\IEEEmembership{Fellow,~IEEE} and
%     Xiao-Ping Zhang,~\IEEEmembership{Fellow,~IEEE}
%   } \\
%   \IEEEauthorblockA{\textit{Shenzhen Key Laboratory of Ubiquitous Data Enabling, Tsinghua Shenzhen \\ International Graduate School, Tsinghua University}} \\
%   \IEEEauthorblockA{ \{liuhb24,thz21,dys24\}@mails.tsinghua.edu.cn, xun.guan@sz.tsinghua.edu.cn, cao@c.titech.ac.jp, xuanzhang@sz.tsinghua.edu.cn, yangli@sz.tsinghua.edu.cn, jsong@tsinghua.edu.cn, xpzhang@ieee.org}
%   \thanks{\IEEEauthorrefmark{2} Corresponding authoress.}
% }

\author{%
  Hanbing Liu\orcidlink{0000-0002-5988-2306},
  Huaze Tang\orcidlink{0000-0002-4463-1766},
  Yansong Du\orcidlink{0000-0001-7972-3807},
  Xun Guan\orcidlink{0000-0001-5045-6004},~\IEEEmembership{Member,~IEEE},
  Yang Cao\orcidlink{0000-0002-6424-8633},~\IEEEmembership{Senior Member,~IEEE},
  Xuan Zhang\orcidlink{0000-0002-7537-4002},~\IEEEmembership{Senior Member,~IEEE},
  Jian Song\orcidlink{0000-0002-6066-9510},~\IEEEmembership{Fellow,~IEEE},
  Xiao-Ping Zhang\orcidlink{0000-0001-5241-0069},~\IEEEmembership{Fellow,~IEEE}, \\
   and Yang Li\orcidlink{0000-0002-2053-6393},~\IEEEmembership{Member,~IEEE}
  \thanks{Yang Li (corresponding author) is with the School of Artificial Intelligence, The Chinese University of Hong Kong (Shenzhen), Shenzhen, China. Email: yangl@cuhk.edu.cn.}
  \thanks{Hanbing Liu, Huaze Tang, and Xiao-Ping Zhang are with the Shenzhen Ubiquitous Data Enabling Key Lab, Tsinghua Shenzhen International Graduate School, Tsinghua University, Shenzhen 518055, China. Emails: \{liuhb24,thz21\}@mails.tsinghua.edu.cn; xpzhang@ieee.org.}%
  \thanks{Yansong Du, Xun Guan, Xuan Zhang, and Jian Song are with Tsinghua Shenzhen International Graduate School, Tsinghua University, Shenzhen 518055, China. Emails: dys24@mails.tsinghua.edu.cn; \{xun.guan, xuanzhang\}@sz.tsinghua.edu.cn; jsong@tsinghua.edu.cn.}%
  \thanks{Yang Cao is with the Department of Computer Science, Institute of Science Tokyo, 2-12-1 Ookayama, Meguro-ku, Tokyo 152-8550, Japan. Email: cao@c.titech.ac.jp.}%
  \thanks{Copyright (c) 2026 IEEE. Personal use of this material is permitted. However, permission to use this material for any other purposes must be obtained from the IEEE by sending a request to pubs-permissions@ieee.org.}%
}

% \author{Anonymous}
% \author{IEEE Publication Technology,~\IEEEmembership{Staff,~IEEE,}}
        % <-this % stops a space
        



\maketitle

\begin{abstract}
% Domain shift is pervasive in real-world applications. Continuous Domain Adaptation (CDA) mitigates large domain shifts by transferring from a source domain to a target domain through intermediate domains; however, most existing methods focus on ordering available domains rather than learning an optimal transfer path. 

Selecting an optimal transfer path, defined by which intermediate domains to visit and in what order, is crucial yet underexplored in Gradual Domain Adaptation (GDA), as it strongly influences stability, efficiency, and final accuracy. Prior works typically fix both the number and the ordering of domains, leading to a tradeoff between adaptation efficiency and cumulative error. To address this limitation, we formulate path learning as a sequential decision problem and propose a reinforcement learning (RL) framework that dynamically selects intermediate domains during training. Our method uses an unsupervised surrogate reward based on Wasserstein distances between disentangled latent embeddings, enabling policy learning without target labels. We estimate the optimal number of intermediate domains via inter-domain Wasserstein distances and encode this estimate as a reward prior, discouraging both overly sparse and overly dense paths. A continuous self-training mechanism further refines the model on each selected domain, jointly improving path quality and predictive performance. Extensive experiments on both a simple dataset (\textit{Rotated MNIST}) and two real-world benchmarks (\textit{ADNI} for medical imaging and a battery capacity dataset) show consistent gains over GDA baselines. Across classification and regression tasks, our method attains high predictive accuracy and yields compact, effective transfer paths, indicating that path-aware RL improves continuous adaptation.

% Extensive experiments on a simple dataset—\textit{Rotated MNIST}—and two complex real-world datasets—\textit{ADNI} for medical image classification and a battery capacity dataset under charging–discharging cycles—demonstrate that our method consistently outperforms CDA baselines, achieving strong predictive performance with compact and effective transfer paths.

\end{abstract}


\section{Introduction}

\begin{figure}[t]
	\begin{center}
		\centerline{\includegraphics[width=0.9\columnwidth]{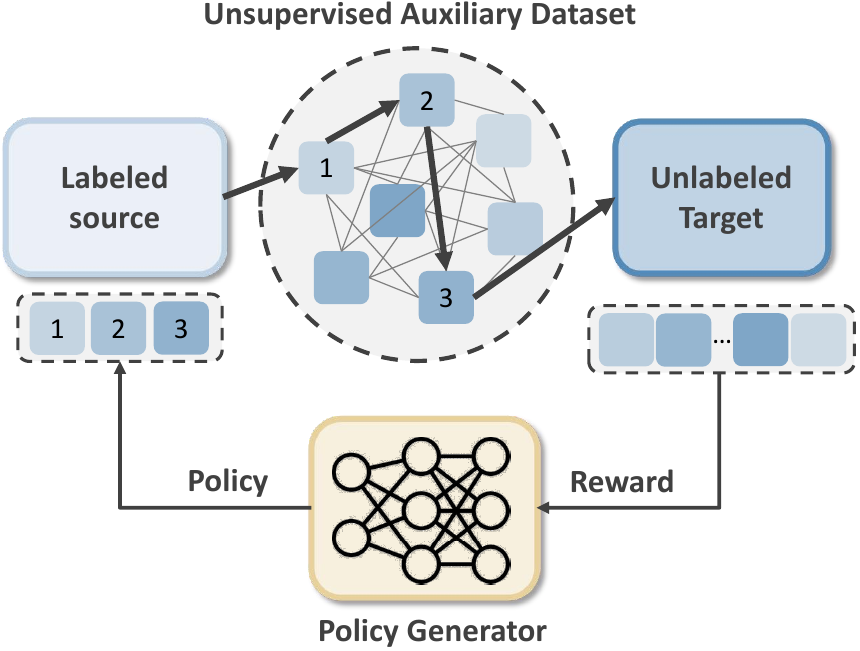}}
		
        \caption{\textbf{Overview of RL-based Gradual Domain Adaptation.} We formulate gradual domain adaptation as a sequential decision problem in which a policy selects intermediate domains to construct a transfer path \(h\) from source to target. The goal is to discover a compact, effective path that reduces domain shift and improves target performance.}

		\label{fig:total_overview}
	\end{center}
 \vspace{-0.5cm}
\end{figure}

Domain shift is a common challenge in real-world applications \cite{chen2022self}. Gradual Domain Adaptation (GDA) addresses this issue by seamlessly transferring from the source domain to the target domain through a sequence of intermediate domains \cite{zhang2021adaptive, pan2009survey}. Traditional GDA techniques—such as self-training, pseudo-labeling, adversarial learning, and optimal transport—have made notable progress \cite{moon2020multi, xu2022delving, wang2020continuously, liu2024enhancing, zhou2022active, kumar2020understanding, hoffman2014continuous, liang2019distant, liang2020we, bitarafan2016incremental, tzinis2022continual}. 
% There are many applications of CDA in everyday life where conditions evolve smoothly rather than change abruptly. Representative examples include medical analysis, where patients' age and physiology vary continuously and labels are scarce and costly (often available only for a single domain); sensor and device drift (e.g., wearables and imaging scanners); and autonomous perception under gradual changes in illumination or weather \cite{liu2020learning, hoffman2014continuous}. In such cases, supervised data may exist for one domain, whereas neighboring domains provide only unlabeled data. Traversing intermediate domains with CDA enables more reliable predictions for the target domain and supports practical deployment.
In the Internet of Things (IoT) era, many GDA applications arise from continuously streaming, sensor-generated data where conditions evolve smoothly rather than change abruptly. Representative examples include medical analysis with wearable or bedside IoT sensors—where patients’ age and physiology vary continuously and labels are scarce and costly (often available only for a single domain) \cite{cheema2025clustered}; sensor and device drift in IoT platforms (e.g., wearables, imaging scanners, and smart manufacturing lines); and autonomous driving systems, where gradual changes in illumination or weather lead to distribution shift in onboard perception models \cite{liu2020learning, hoffman2014continuous}. In such cases, supervised data may exist for one domain, whereas neighboring domains provide only unlabeled telemetry collected at the edge. Traversing intermediate domains with GDA—potentially combined with edge/cloud processing and lightweight on-device adaptation—enables more reliable predictions for the target domain and supports practical IoT deployment \cite{liu2025establishing, cho2025multi}.

Dynamically selecting intermediate domains without explicit metadata remains a difficult open problem in GDA \cite{ortiz2019cdot}. Recent efforts aim to improve domain ordering and reduce error propagation: for example, \cite{chen2021gradual} proposed a progressive domain discriminator to generate domain sequences without pre-defined indices, while \cite{liu2024enhancing} introduced a Wasserstein-based transfer curriculum that orders intermediate domains by Wasserstein distance and mitigates cumulative errors via a multi-path strategy. Yet these methods primarily focus on sorting available domains. The resulting sequence of domains, i.e., the \textit{transfer path}, is not guaranteed to be optimal: a sparse path leads to large gaps between consecutive domains and is prone to negative transfer, while a dense path requires longer training and may accumulate errors. Hence, it is necessary to incorporate dynamic transfer path learning during the adaptation process to retain only the essential domains for optimal transfer.

% Learning the optimal transfer path across multiple intermediate domains is a challenging combinatorial optimization problem \cite{xu2018reinforced}. We address this by framing path selection as a sequential decision process and proposing a reinforcement learning (RL) policy that adaptively chooses intermediate domains during CDA (Figure~\ref{fig:total_overview}). Unlike prior RL-based CDA methods \cite{huang2022curriculum, gao2022efficient, xu2018reinforced, chen2018policy} that rely on target labels or increased architectural complexity, we introduce an unsupervised surrogate reward computed from distances between domain feature distributions, enabling label-free policy updates. Building on theory that suggests an optimal number of intermediate domains can be estimated via inter-domain Wasserstein distances \cite{wang2022understanding}, we encode this insight as a prior in the reward to discourage overly sparse (negative transfer) and overly dense (error accumulation) paths. To improve robustness and efficiency, we disentangle representations into domain-invariant and domain-specific components and construct low-dimensional latent domain embeddings, yielding more accurate estimates of domain shift. A continuous self-training mechanism further refines the model on each selected domain using pseudo-labels. Together, our RL-based CDA algorithm allows the framework to automatically determine both the \emph{sequence} and the \emph{number} of intermediate domains needed for effective continuous adaptation.

Most prior GDA methods fix the number and order of intermediate domains, rather than learning the transfer path. We instead view transfer-path learning as a combinatorial optimization problem \cite{xu2018reinforced}: the learner must choose which intermediate domains to visit and in what sequence, balancing adaptation efficiency against error accumulation. To address this, we formulate path selection as a sequential decision-making task and propose a reinforcement learning (RL) framework that adaptively selects intermediate domains during GDA (Figure~\ref{fig:total_overview}). 

Unlike prior RL-based approaches \cite{huang2022curriculum, gao2022efficient, xu2018reinforced, chen2018policy} that rely on target labels or increased architectural complexity, our method introduces an unsupervised surrogate reward based on distances between domain feature distributions, enabling label-free policy updates. Moreover, inspired by theoretical insights suggesting that the optimal number of intermediate domains can be inferred from inter-domain Wasserstein distances \cite{wang2022understanding}, we incorporate this principle into the reward design to discourage both overly sparse (negative transfer) and overly dense (error accumulation) paths. To further enhance robustness and efficiency, we disentangle representations into domain-invariant and domain-specific components and construct low-dimensional latent domain embeddings, yielding more accurate estimates of domain shift. A continuous self-training mechanism then refines the model on each selected domain using pseudo-labels. Together, these components form a unified RL-based GDA framework that not only determines the \emph{sequence} and \emph{number} of intermediate domains automatically, but also ensures efficient, robust, and label-free continuous adaptation.

To the best of our knowledge, this is the first work to integrate reinforcement learning and theoretically guided optimal path length into a unified GDA framework. Extensive evaluations on both simple scenarios, such as handwritten digit recognition, and complex real-world tasks, including medical image classification and battery capacity estimation on an IoT battery telemetry dataset collected under charging–discharging cycles within a Battery Management System (BMS) setting, demonstrate the superiority of our approach in terms of prediction accuracy and transfer path optimization.

The main contributions of this work are summarized as follows:

\begin{itemize}
\item[1)] \textbf{Adaptive transfer-path learning with continuous self-training:} We design an RL-based framework that dynamically selects intermediate domains during GDA and continuously self-trains on each selected domain, jointly improving path quality and predictive performance.
\item[2)] \textbf{Wasserstein-based path-length prior:} We compute inter-domain Wasserstein distances to estimate the optimal number of intermediate domains and encode this estimate as a reward prior, discouraging overly sparse or overly dense paths.
\item[3)] \textbf{Label-free reward design with disentangled embeddings:} We construct an unsupervised reward from Wasserstein distances between disentangled latent embeddings, enabling policy learning without target labels and improving stability.
\end{itemize}

Compared with our preliminary work \cite{liu2025reinforced}, this paper introduces a theoretically guided path-length prior, adds continuous self-training, and extends the evaluation to both classification and regression datasets.
First, we incorporate prior knowledge of the optimal path length into our RL-based algorithm and design a more accurate reward function, which enables more reliable transfer path selection while avoiding overly sparse or overly dense paths. Second, we reformulate the problem within a continuous self-training framework, where the model iteratively refines itself on each selected intermediate domain using pseudo-labels. Third, we conduct more extensive experiments by adding a more challenging real-world IoT dataset, including a regression task on battery charging–discharging capacity prediction from continuous IoT telemetry (BMS sensor streams), whereas our previous work focuses only on classification tasks. We also re-implement and evaluate our method across all datasets to demonstrate consistent improvements over our earlier results. Finally, we adopt larger-scale foundation models (e.g., ViT \cite{yuan2021tokens}) as base models to study the effect of scaling, and we further analyze the role of prior information in determining the optimal path length of intermediate domains.

The remainder of this paper is organized as follows. Section \ref{sec:related_work} reviews related work on unsupervised domain adaptation, gradual domain adaptation, and intermediate domain selection. Section \ref{sec:background} provides background on mutual information estimation and policy gradient methods. Section \ref{sec:methodology} presents the proposed reinforcement-learning-based framework for gradual domain adaptation, including feature disentanglement, continuous self-training, and policy generation. Section \ref{sec:experiment} reports the experimental results and analysis on both benchmark and real-world datasets. Finally, Section \ref{sec:conclusion} concludes the paper and discusses future work.

\section{Related Work}
\label{sec:related_work}

{The domain adaptation literature contains several closely related terms that are sometimes used interchangeably. In this paper, we use \emph{continual domain adaptation} to denote sequential adaptation with explicit forgetting mitigation, \emph{continuous domain adaptation} to denote robustness under continuously evolving (often time-varying) shifts, and \emph{gradual domain adaptation} to denote adaptation from a labeled source to a \emph{specific} target via progressively shifting intermediate distributions \cite{xu2022delving, he2024gradual}. Under these definitions, \textbf{our setting falls within gradual domain adaptation}. We further study a practical variant with an intermediate-domain candidate pool (or discretized pseudo-domains), and jointly learn a transfer path/schedule and a target-adapted model without target labels.}

{To avoid ambiguity, Table~\ref{tab:terminology} summarizes the goals, assumptions, and typical outputs of these settings. We then review UDA (Section~\ref{sec:uda}), GDA (Section~\ref{sec:gda}), and intermediate domain selection / RL-based curricula (Section~\ref{sec:ds}), which are most closely related to our transfer-path learning formulation.}

\begin{table*}[t]
\centering
\scriptsize
\caption{{\textbf{Terminology clarification.} We distinguish \emph{continuous}, \emph{continual}, and \emph{gradual} domain adaptation, and position our work within \emph{gradual DA}.}}
\label{tab:terminology}
\setlength{\tabcolsep}{5pt}
\begin{tabular}{l|p{3.8cm}|p{3.8cm}|p{3.6cm}}
\toprule
\textbf{Setting} & \textbf{Primary Goal} & \textbf{Core Assumption} & \textbf{Typical Output} \\
\midrule
Continual DA &
Adapt over time while mitigating forgetting on previously encountered domains. &
Domains/tasks arrive sequentially; access to past-domain data may be limited. &
A continually updated model (e.g., with memory/replay/regularization). \\
\midrule
Continuous DA &
Maintain robustness under continuously evolving domain shifts. &
Shifts evolve smoothly/continuously (often time-varying), rather than a single discrete jump. &
A model robust to ongoing distribution changes (often without an explicit target endpoint). \\
\midrule
Gradual DA &
Adapt from a labeled source to a specific target through progressively shifting intermediate distributions. &
A target endpoint exists; intermediate shifts are gradual/ordered (may be discretized in practice). &
An adapted model for the target (often using a given or estimated intermediate progression). \\
\midrule
\textbf{This paper (Gradual DA)} &
\textbf{Jointly learn a transfer path/schedule and a target-adapted model with strong target performance (without target labels).} &
\textbf{Fixed target endpoint with a candidate pool of intermediate domains (or discretized pseudo-domains).} &
\textbf{(i) a learned transfer policy/path and (ii) a target-adapted model after following the learned schedule.} \\
\bottomrule
\end{tabular}
\end{table*}

\subsection{Unsupervised Domain Adaptation}
\label{sec:uda}
Unsupervised domain adaptation (UDA)~\cite{pmlr-v37-ganin15} aims to adapt models trained on a labeled source domain to an unlabeled target domain. The core challenge lies in the distribution discrepancy between source and target, which often degrades generalization on the target domain. To reduce this discrepancy, many methods learn domain-invariant representations by aligning source and target distributions~\cite{sun2017correlation, sun2016deep, gabourie2019learning, zhang2021deep}, while others perform adversarial alignment with a domain discriminator~\cite{tzeng2017adversarial, ganin2016domain, hoffman2018cycada}. More recently, UDA has also benefited from large-scale pre-trained vision-language models and prompt learning, which improve cross-domain transferability by exploiting richer semantic priors~\cite{bai2024prompt, du2024domain, lai2024empowering}. Some recent studies further consider predictive reliability under domain shift, such as uncertainty estimation in UDA~\cite{hu2024pseudo}. However, these methods still mainly focus on single-step source-to-target adaptation. When the domain evolves over time and the accumulated shift becomes substantial, repeatedly applying UDA may not effectively mitigate the compounding mismatch; without additional labels, maintaining satisfactory target performance remains challenging~\cite{saito2019semi}. This motivates gradual domain adaptation, which explicitly leverages intermediate shifts to bridge large source--target gaps.

\subsection{Gradual Domain Adaptation}
\label{sec:gda}
Directly transferring knowledge from a source domain to a target domain becomes difficult when the distribution divergence is large. Gradual Domain Adaptation (GDA) addresses this issue by leveraging intermediate domains (or intermediate shifts) that progressively bridge the source and target. By adapting the model through these intermediate distributions, GDA can mitigate error accumulation and enable more effective adaptation~\cite{ben2010theory, zhao2019learning}. More recently, theoretical and algorithmic advances have further strengthened this direction. For example, recent work has provided a more systematic theoretical foundation for GDA~\cite{he2024gradual}, while newer methods have explored improved intermediate-domain construction and continuous transition modeling, such as gradient-flow-based domain generation~\cite{zhuang2024gradual}, Wasserstein-based transfer curricula with multi-path optimization~\cite{liu2024enhancing}, and sliding-window adversarial training for gradual adaptation~\cite{wang2025swat}.

A widely adopted solution is self-training~\cite{kumar2020understanding, abnar2021gradual, wang2022understanding, liang2019distant, liang2020we, zou2018unsupervised, zou2019confidence}, where a model assigns pseudo-labels to the next intermediate domain and iteratively updates itself. Another line of work uses adversarial learning to enforce distributional consistency across domains~\cite{wang2020continuously, bitarafan2016incremental, wulfmeier2018incremental}. When real intermediate domains are unavailable, some studies synthesize intermediate sequences between source and target~\cite{cui2020gradually, gong2019dlow}, and more recent work further generates label-preserving intermediate domains through gradient-flow-based modeling~\cite{zhuang2024gradual}. Optimal-transport (OT) based methods have also been explored: CDOT~\cite{ortiz2019cdot} formulates GDA as a continuous OT problem and solves it via forward--backward splitting with Sinkhorn iterations, and W-MPOT~\cite{liu2024enhancing} proposes a Wasserstein-based transfer curriculum with a multi-path strategy to reduce cumulative errors.

While these methods demonstrate the benefit of gradual transitions, many still rely on fixed, heuristic, or metadata-dependent sequences of intermediate domains. In contrast, our work introduces \emph{transfer-path selection} as a central algorithmic problem within gradual DA and provides a unified framework that \emph{jointly} learns (i) an effective intermediate schedule and (ii) a strong target-adapted model, without requiring target labels or domain metadata.

\subsection{Intermediate Domain Selection}
\label{sec:ds}
Classical GDA methods often assume that data can be partitioned into discrete domains with explicit indices or domain labels. In practice, continuously evolving data streams rarely arrive with such annotations, making it difficult to exploit temporal or distributional continuity. A common workaround uses meta-information (e.g., timestamps) to cluster samples into intermediate domains~\cite{kumar2020understanding, wulfmeier2018incremental, hoffman2014continuous}; however, such auxiliary information may be unavailable~\cite{chen2021gradual}. Several methods attempt to infer domain progressions without predefined indices, e.g., using progressive discriminators~\cite{chen2021gradual}, but these approaches often impose assumptions on the transition region and may struggle with outliers that are unsuitable as intermediates. More recently, path-aware and sequence-construction strategies have received increasing attention. For example, recent studies explore compact domain-sequence construction and path learning under large shifts, including graph-based gradual adaptation frameworks that explicitly optimize intermediate progressions rather than relying on predefined orders~\cite{lei2025gradual, zeng2025pave}.

Reinforcement learning (RL) has been explored to adaptively select transfer curricula beyond fixed heuristics~\cite{huang2022curriculum, gao2022efficient, xu2018reinforced, chen2018policy, liu2020learning, liu2019reinforced}. These methods typically cast adaptation as sequential decision-making, where an agent chooses the order of intermediate domains or samples based on a reward signal. However, many existing RL-based approaches rely on target labels for reward computation or require additional components to model domain relations, limiting applicability in fully unsupervised settings and increasing training complexity. Recent GDA methods also highlight the importance of learning better intermediate schedules or paths, but they do not directly address label-free transfer-path selection in the way considered in this work~\cite{liu2024enhancing, wang2025swat, zeng2025pave}.

In contrast, our method learns intermediate-domain selection under \emph{label-free} rewards derived from distribution discrepancies, and integrates this with a continuous self-training loop to produce a target-adapted model. This enables adaptive, data-driven path discovery even when explicit domain metadata is absent, while remaining compatible with practical discretization of streaming data into pseudo-domains.

\section{Background}
\label{sec:background}

\subsection{Mutual Information Neural Estimator}
\label{sec:mi}

We utilize mutual information (MI) to facilitate feature disentanglement. MI is a fundamental information-theoretic measure that quantifies the statistical dependency between two random variables $X$ and $Z$ \cite{kraskov2004estimating}. It is formally defined as:

 \begin{equation} I(X ; Z) = \int_{\mathcal{X} \times \mathcal{Z}} \log \left( \frac{d \mathbb{P}_{XZ}}{d (\mathbb{P}_X \otimes \mathbb{P}_Z)} \right) d\mathbb{P}_{XZ}, \end{equation}
where $\mathbb{P}_{XZ}$ is the joint probability distribution of $X$ and $Z$, and $\mathbb{P}_X$ and $\mathbb{P}_Z$ are their respective marginal distributions. Given the substantial computational complexity of calculating MI directly, we utilize the Mutual Information Neural Estimator (MINE) \cite{belghazi2018mutual}, which provides a practical approach to estimate MI from $n$ i.i.d. samples using a neural network $T_\theta$ parameterized by $\theta$:

\begin{equation} \widehat{I(X; Z)}_n = \sup_{\theta \in \Theta} \mathbb{E}_{\mathbb{P}_{XZ}^{(n)}}[T_\theta] - \log \left(\mathbb{E}_{\mathbb{P}_X^{(n)} \otimes \hat{\mathbb{P}}_Z^{(n)}}\left[e^{T_\theta}\right]\right). \end{equation}

The MI estimation's lower bound implemented in our neural network model is given by:
\begin{equation} I(X ; Z) \approx \frac{1}{n} \sum_{i=1}^n T_\theta(\boldsymbol{x}^{(i)}, \boldsymbol{z}^{(i)}) - \log \left(\frac{1}{n} \sum_{i=1}^n e^{T_\theta(\boldsymbol{x}^{(i)}, \overline{\boldsymbol{z}}^{(i)})}\right), 
\label{eq:mi}
\end{equation}
where $(\boldsymbol{x}^{(i)}, \boldsymbol{z}^{(i)})$ represent samples from the joint distribution and $\overline{\boldsymbol{z}}^{(i)}$ are sampled from the marginal distribution. This neural network-based approach, known as MINE, provides a scalable solution for estimating MI on large datasets. Its application to our feature disentanglement framework is discussed in Section~\ref{sec:disentanglement}.

\subsection{Policy Gradient}
\label{sec:pg}

In this work, we employ a neural network-based policy generator within the RL framework, utilizing the classical policy gradient method. This method models the policy $\pi(a|s; \theta)$ as a continuous reward function, optimized through gradient ascent to maximize the expected value of the value function, \(J(\theta) = \mathbb{E}_s[V(s; \theta)]\). The policy network, parameterized by $\theta$, dynamically adjusts action probabilities in response to reward outcomes to enhance decision-making over time.

The state value function $V(s;\theta)$ and the cumulative reward function \(Q(s, a)\) are defined as follows:
\begin{equation}
    \begin{gathered}
        V(s;\theta)=\sum_{a} \pi(a|s;\theta) \cdot Q(s, a), \\
        Q(s, a)=\mathbb{E}_{a\sim\pi(\cdot|s;\theta)}\left[\sum_{k=T} \gamma^{k-T} R_k(s, a, s^{\prime})\right],
    \end{gathered}
    \label{eq:cumulative_reward}
\end{equation}
where $\gamma$ denotes the discount factor, and $R_k(s, a, s^{\prime})$ represents the single-step reward. Policy updates are conducted using gradient ascent:

\begin{equation}
\begin{gathered}
    \theta \leftarrow \theta+\tau \nabla_{\theta} J(\theta), \\
    \nabla_\theta J(\theta)=\mathbb{E}_{a\sim\pi(\cdot|s;\theta)}[\nabla_\theta \log\pi(a|s;\theta) \cdot Q(s, a)],
    \label{eq:gradient_flow}
    \end{gathered}
\end{equation}
which adjusts the likelihood of actions based on their reward, promoting adaptive and strategic learning in dynamic environments, detailed in Section \ref{sec:policy}.

% =========================================

\begin{figure*}[ht]
	\begin{center}
		\centerline{\includegraphics[width=0.9\textwidth]{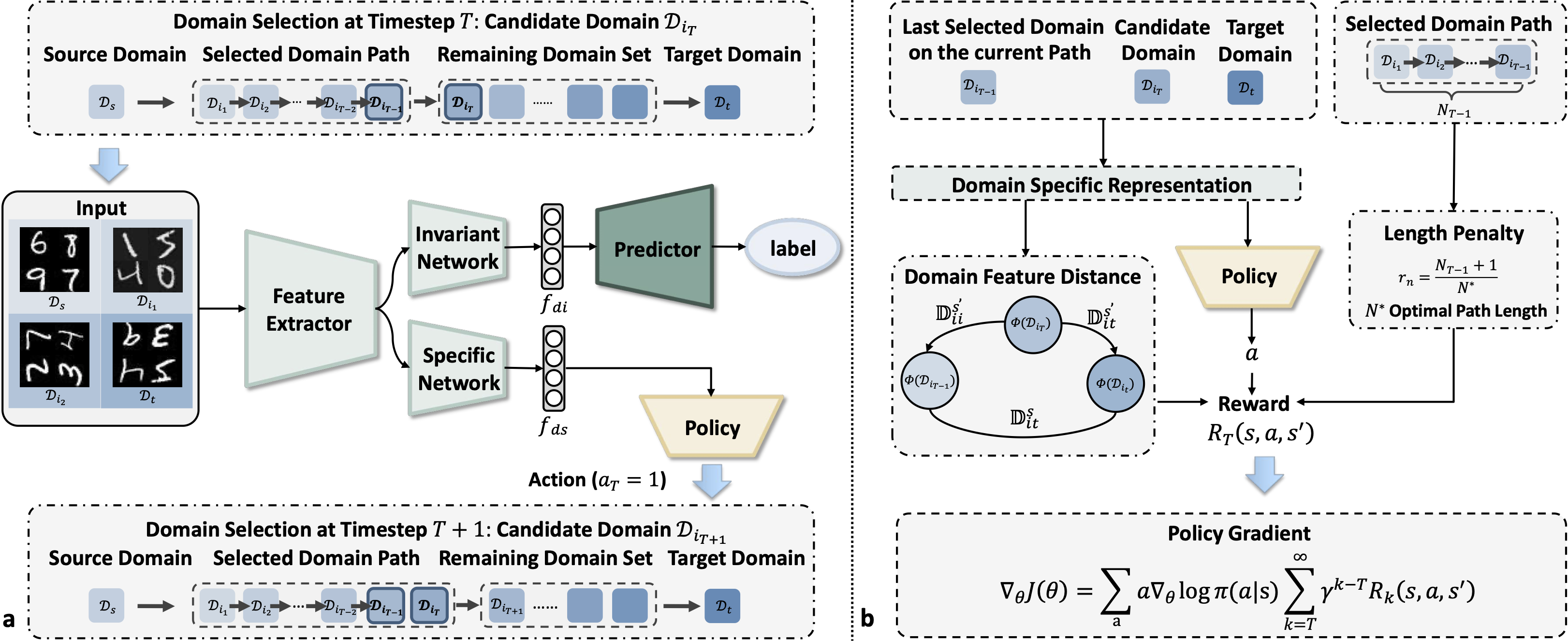}}
        \caption{\textbf{Framework of the proposed method.}
\textbf{(a) RL-based domain selection process.} At time step \(T\), the policy evaluates a candidate intermediate domain from the remaining domain set. Samples from the source, the candidate, and the target domain are processed by a shared feature extractor with invariant and specific branches, producing domain-invariant features \(f_{di}\) and domain-specific features \(f_{ds}\). The predictor uses \(f_{di}\) to generate predictions, while the policy network takes \(f_{ds}\) and outputs an accept/reject decision. If \(a_T=1\), the candidate is appended to the selected path; otherwise, it is discarded. This procedure repeats until all candidates are considered.
\textbf{(b) Unsupervised reward.} Using the domain-specific features of the last selected domain on the current path \(\mathcal{D}_{i_{T-1}}\), the candidate domain \(\mathcal{D}_{i_T}\), and the target domain \(\mathcal{D}_t\), we compute domain space distances and a path-length penalty guided by the optimal path length \(N^{\ast}\). Together with the action \(a_T\), these terms define the reward in Eq.~(\ref{eq:reward}). The policy is then optimized via policy gradients to discover compact, effective transfer paths.}
		\label{fig:overview}
	\end{center}
 \vspace{-0.5cm}
\end{figure*}

\section{Methodology}
\label{sec:methodology}

\subsection{Problem Definition}

% This research considers a CDA scenario with a labeled source domain and multiple unlabeled auxiliary domains. Let the domain index set be $\mathcal{G}=\mathcal{G}_s\cup\mathcal{G}_t\cup\mathcal{G}_{i_k}$, partitioned into source ($\mathcal{G}_s$), target ($\mathcal{G}_t$), and intermediate ($\mathcal{G}_{i_k}$) domains. The source domain $\mathcal{D}_s$ provides labeled triples $(\boldsymbol{x}^s_j, y^s_j, g^s_j)$, where $\boldsymbol{x}^s_j$ is a feature vector, $y^s_j$ its label, and $g^s_j$ the domain index, for $j=1,\dots,n_s$. The unlabeled target domain $\mathcal{D}_t$ consists of pairs $(\boldsymbol{x}^t_j, g^t_j)$ for $j=1,\dots,n_t$. Each unlabeled intermediate domain $\mathcal{D}_{i_k}$ contains pairs $(\boldsymbol{x}^i_j, g^i_j)$ for $j=1,\dots,n_{i_k}$ and $k=1,\dots,K$, so there are $K$ intermediate domains in total. The vectors $\boldsymbol{x}^t_j$ and $\boldsymbol{x}^i_j$ are indexed by $g^t_j\in\mathcal{G}_t$ and $g^i_j\in\mathcal{G}_{i_k}$, respectively. We formulate the reinforced domain selection problem via a transfer path
% \[
% h=(\mathcal{D}_{i_1}, \mathcal{D}_{i_2}, \dots,\mathcal{D}_{i_L}),
% \]
% where $L\le K$ and $l$ is the index of the $l$-th intermediate domain on the path. The goal is to find an optimal path $\hat{h}$ such that, by transferring source domain along $\hat{h}$ during training, we can accurately infer the target labels $\{y^t_j\}_{j=1}^{n_t}$ for $\mathcal{D}_t$, using both the labeled source data and structural information from the intermediate domains.

We consider a GDA setting with one labeled source domain and multiple unlabeled auxiliary (intermediate) domains, together with an unlabeled target domain. Let the domain–index set be
\(\mathcal{G}=\mathcal{G}_s\cup\mathcal{G}_t\cup\mathcal{G}_i\), partitioned into source \((\mathcal{G}_s)\), target \((\mathcal{G}_t)\), and intermediate \((\mathcal{G}_i)\) indices.
The labeled source domain \(\mathcal{D}_s\) provides triples
\(\{(\boldsymbol{x}^s_j, y^s_j, g^s_j)\}_{j=1}^{n_s}\),
where \(\boldsymbol{x}^s_j\) is the feature vector, \(y^s_j\) its label, and \(g^s_j\in\mathcal{G}_s\) the domain index.
The unlabeled target domain \(\mathcal{D}_t\) contains pairs
\(\{(\boldsymbol{x}^t_j, g^t_j)\}_{j=1}^{n_t}\) with \(g^t_j\in\mathcal{G}_t\).
For each of the \(K\) unlabeled intermediate domains \(\{\mathcal{D}_{i_k}\}_{k=1}^K\), we write
\(\mathcal{D}_{i_k}=\{(\boldsymbol{x}^{i_k}_j, g^{i_k}_j)\}_{j=1}^{n_{i_k}}\) with \(g^{i_k}_j\in\mathcal{G}_i\).

We formulate reinforced domain selection problem via a transfer path
\begin{equation}
h=\big(\mathcal{D}_{i_{1}}, \mathcal{D}_{i_{2}}, \ldots, \mathcal{D}_{i_{L}}\big),
\end{equation}
where \(L\le K\) is the path length and \(i_{\ell}\in\{1,\dots,K\}\) denotes the index of the \(\ell\)-th selected intermediate domain.
The objective is to learn an optimal transfer path \(\hat{h}\) such that adapting sequentially from \(\mathcal{D}_s\) along \(\hat{h}\) enables accurate inference of the target labels \(\{y^t_j\}_{j=1}^{n_t}\) on \(\mathcal{D}_t\), leveraging both the labeled source data and the structural information provided by the intermediate domains.

\subsection{Overall Framework} 

We present a novel approach that integrates reinforcement learning with feature disentanglement to address the challenges of domain selection in GDA, as depicted in Figure \ref{fig:overview}. Our methodology utilizes a dataset consisting of a labeled source domain, multiple unlabeled intermediate domains, and a target domain. A feature extractor \(F\) isolates common features across these domains, which are subsequently processed by an invariant network \(I\) and a specific network \(S\). The invariant network extracts domain-invariant features \(f_{di}\), while the specific network focuses on domain-specific features \(f_{ds}\), with mutual information ensuring the independence of these components. Subsequently, \(f_{ds}\) from intermediate domains feed into a policy generation network \(P\), which formulates a selection strategy via a policy gradient algorithm based on the discrepancies between the domains. During inference, the trained networks \(\hat{F}\), \(\hat{I}\), and predictor \(\hat{C}\) collaborate to predict labels in the target domain. In the following subsections, we describe each component of the framework in detail, including feature disentanglement, continuous self-training, and reinforcement-learning-based domain selection.

\subsection{Feature Disentanglement}
\label{sec:disentanglement}

To enhance feature alignment and decomposition, we employ a feature extractor $F$, along with an Invariant network $I$ and a Specific network $S$. Initially, all domains are input into the feature extractor to derive common features. These are subsequently handled by networks $I$ and $S$ to extract domain-invariant and domain-specific features, respectively, ensuring targeted feature isolation for subsequent analysis. 
This configuration enables a consistent feature representation across the source, target, and intermediate domains through the Invariant network, enhancing domain adaptation, while the Specific network helps accurately assess domain shifts by maintaining distinct feature representations.
The features are categorized into two types: domain-invariant feature \( f_{di} \) and domain-specific feature \( f_{ds} \). These features are further divided into three components for each domain type: \( f_{di}^s \), \( f_{di}^i \), and \( f_{di}^t \) which represent the domain-invariant features of the source, intermediate, and target domains, respectively. Similarly, \( f_{ds}^s \), \( f_{ds}^i \), and \( f_{ds}^t \) correspond to the domain-specific features. The features $f_{di}$ and $f_{ds}$ are learned by optimizing mutual-information objectives that promote their independence, as detailed in Section~\ref{sec:mi}.

% Given the substantial computational complexity of calculating MI directly, we utilize the Mutual Information Neural Estimator (MINE) \cite{belghazi2018mutual}, which provides a practical approach to estimate MI from $n$ i.i.d. samples using a neural network $T_\theta$. In our neural network model, the lower bound of mutual information estimation is implemented as
% \begin{equation} I(X ; Z) = \frac{1}{n} \sum_{i=1}^n T_\theta(\boldsymbol{x}^{(i)}, \boldsymbol{z}^{(i)}) - \log \left(\frac{1}{n} \sum_{i=1}^n e^{T_\theta(\boldsymbol{x}^{(i)}, \overline{\boldsymbol{z}}^{(i)})}\right),
% \label{eq:mi}
% \end{equation}
% where $(\boldsymbol{x}^{(i)}, \boldsymbol{z}^{(i)})$ represent samples from the joint distribution and $\overline{\boldsymbol{z}}^{(i)}$ are sampled from the marginal distribution. This neural network-based methodology offers a scalable solution for estimating MI in extensive datasets.

The loss functions for the invariant and specific networks, $\mathcal{L}_{mi}$ and $\mathcal{L}_{ms}$ respectively, are defined as follows:

\begin{equation}
        \mathcal{L}_{mi} = -[I(f_{di}^s; f_{di}^i) +I(f_{di}^s; f_{di}^t)+I(f_{di}^i; f_{di}^t)],
\label{eq:lmi}
\end{equation}
\begin{equation}
        \mathcal{L}_{ms}  = I(f_{ds}^s; f_{ds}^i)+I(f_{ds}^s; f_{ds}^t)+I(f_{ds}^i; f_{ds}^t),
\label{eq:lms}
\end{equation}
where $I$ denotes the mutual information estimation as defined in Equation (\ref{eq:mi}). The invariant network strives to maximize the pairwise mutual information, while the specific network aims to minimize it. By isolating both unified and distinctive features, we improve the efficiency of transfer processes and support the development of policy generation.

\subsection{Continuous Self-Training}

We adapt the predictor \(C\) via empirical risk minimization (ERM), using ground-truth labels from the labeled source domain and pseudo-labels for the unlabeled intermediate domains. In particular, we perform continuous self-training on the sequence of unlabeled intermediate domains $\{\mathcal{D}_{i_k}\}_{k=1}^{K}$ and the target domain $\mathcal{D}_t$. At each iteration $k=1,\ldots,K$, we consider the source domain, the target domain, and the $k$-th selected intermediate domain $\mathcal{D}_{i_k}$. Their samples are passed through the feature extractor and the invariant/specific branches to obtain domain-invariant features $f_{di}$. The predictor $C_k$ is then updated using labeled source data and, when available ($k>1$), pseudo-labeled intermediate data. 

For classification tasks, the cross-entropy loss is defined as
\begin{align}
\mathcal{L}_{\text{CE}}(C_k)
&= -\,\mathbb{E}\!\Big[
\sum_{m=1}^{M} \mathds{1}[m=y^s]\log\!\big([C_k(f_{di}^s)]_m\big) \nonumber\\
&\qquad\qquad\;\;+\sum_{m=1}^{M} \mathds{1}[m=\hat{y}^i]\log\!\big([C_k(f_{di}^i)]_m\big)
\Big], \label{eq:ce}\\
\hat{y}^i&=\arg\max_{m}\,[C_{k-1}(f_{di}^i)]_m ,
\end{align}
where $M$ is the number of classes; $f_{di}^s$ and $f_{di}^i$ are the domain-invariant features for the source and the $k$-th intermediate domain; and $\hat{y}^i$ is the hard pseudo-label predicted by the previous predictor $C_{k-1}$. In the first iteration ($k=1$), only the source term is used; for $k>1$, the pseudo-labeled intermediate term is added.

For regression tasks, the pseudo-label $\hat{y}^i \in \mathbb{R}$ is directly given by the output of the previous regressor $C_{k-1}$:
\begin{align}
\hat{y}^i = C_{k-1}(f_{di}^i).
\end{align}
We then update $C_k$ using both labeled source data and pseudo-labeled intermediate data with a mean squared error (MSE) loss:
\begin{align}
\mathcal{L}_{\text{MSE}}(C_k)
&= \mathbb{E}\!\Big[
\|C_k(f_{di}^s) - y^s\|_2^2
+ \|C_k(f_{di}^i) - \hat{y}^i\|_2^2
\Big],
\label{eq:mse}
\end{align}
where $y^s$ denotes the ground-truth regression label of the source domain, and $\hat{y}^i$ is the pseudo-label of the current intermediate domain. As in the classification setting, only the source term is used when $k=1$, while the pseudo-labeled term is included for $k>1$.

Following \cite{wang2022understanding}, the generalization bound of gradual self-training satisfies
\begin{align}
\varepsilon_T(C_T)
&\le \varepsilon_S(C_S)
+\inf_{\mathcal{P}}
\tilde{\mathcal{O}}\!\left(
K\,\Delta_{\max}+\frac{K}{\sqrt{n}}+\sqrt{\frac{1}{nK}}
\right), \nonumber\\
\Delta_{\max} &\ge \frac{1}{K}\sum_{k=1}^{K} W_p\!\big(\mu_{k-1},\mu_k\big),
\label{eq:bound}
\end{align}
where $\varepsilon_S$ and $\varepsilon_T$ denote the risks of the source and final target predictors ($C_S$ and $C_T$), $\mathcal{P}$ is the set of $K$-step paths from source to target, $n$ is the per-domain sample size, and $W_p$ is the $p$-Wasserstein distance (we follow \cite{wang2022understanding} and take $p=\infty$). Here $\mu_k$ denotes the distribution of the $k$-th domain, and $\Delta_{\max}$ upper-bounds the average distance between consecutive domains.

Minimizing the bound in~\eqref{eq:bound} with respect to $K$ yields
\begin{align}
N^{\ast}
&= \max\!\left\{
\frac{W}{\Delta_{\max}},\;
\tilde{\mathcal{O}}\!\left(\big(1+\Delta_{\max}\sqrt{n}\big)^{-2/3}\right)
\right\},
\label{eq:optimal_t}
\end{align}
where $W=W_p(\mu_S,\mu_T)$ is the Wasserstein distance between source and target. The constraint $N^*\Delta_{\max}\!\ge\!W$ ensures that the cumulative step length is at least as large as the source–target geodesic. The inverse relationship between $N^*$ and $\Delta_{\max}$ implies that when consecutive domains are far apart (large $\Delta_{\max}$), fewer intermediate domains are preferable, since self-training on distant domains accumulates more prediction error.

In practice, we bound the output range and constrain network capacity (depth and width), thereby satisfying the assumptions in \cite{wang2022understanding}. We then estimate \(\Delta_{\max}\) and \(W\) from the raw features of each dataset and compute \(N^{\ast}\) via~\eqref{eq:optimal_t}. The resulting \(N^{\ast}\) serves as an adaptive prior for the subsequent RL-based policy, providing a theory-guided schedule that specifies the transfer path length and improves performance while controlling error accumulation.

\subsection{Policy Generation}
\label{sec:policy}

% We employ a joint training strategy for the feature extractor and the policy generator as shown in Algorithm \ref{algr:training}. 

% The training of the policy generator leverages a classical reinforcement learning algorithm, the policy gradient method \cite{silver2014deterministic}. 

We employ reinforcement learning (RL) to generate policies for domain selection. At time step \(T\), the intermediate domains are partitioned into two evolving sets: the \emph{selected domain path} \(\mathcal{G}_i^{s,T}\), which records the sequence chosen so far, and the \emph{remaining domain set} \(\mathcal{G}_i^{r,T}\), which contains all unselected domains. At each step, the agent observes the current path and a candidate from \(\mathcal{G}_i^{r,T}\), and decides whether to accept or reject it. If accepted, the candidate is appended to \(\mathcal{G}_i^{s,T}\) and removed from \(\mathcal{G}_i^{r,T}\); if rejected, it is removed from \(\mathcal{G}_i^{r,T}\) while the path remains unchanged. This process repeats until all candidates have been evaluated, after which the selected path \(\mathcal{G}_i^{s,T_{\text{end}}}\) constitutes the transfer path \(h=(\mathcal{D}_{i_1},\ldots,\mathcal{D}_{i_L})\). We formalize domain selection as a Markov decision process (MDP) \(\langle \mathcal{S}, \mathcal{A}, P, R, \gamma \rangle\), where:

\textbf{State:}
\(\mathcal{S}\) is the state space. At time step \(T\), the state \(s_T\in\mathcal{S}\) encodes domain-specific features of (i) the last selected intermediate domain on the current path, denoted as $\mathcal{D}_{i_{{T-1}}}$, (ii) the candidate intermediate domain under consideration, denoted as $\mathcal{D}_{i_{T}}$, and (iii) the target domain, denoted as $\mathcal{D}_{t}$, together with the number of selected domains so far:
\begin{equation}
s_T \;=\; \bigl(\,\Phi(\mathcal{D}_{i_{T-1}}),\; \Phi(\mathcal{D}_{i_T}),\; \Phi(\mathcal{D}_t),\; N_{T-1}\,\bigr),
\end{equation}
where \(\Phi(\cdot)\) is the domain-specific feature encoder. Here,
\(i_{T-1}\in \mathcal{G}_i^{s,T}=\{i_1,\ldots,i_{T-1}\}\) is the last index of the already selected intermediate domains, and
\(i_T\in \mathcal{G}_i^{r,T}\subset\{1,\ldots,K\}\setminus \{i_1,\ldots,i_{T-1}\} \) denotes the index of the current candidate.
By convention, if no intermediate domain is selected (i.e. $N_{T-1}=0$), we set \(\mathcal{D}_{i_{{T-1}}}\equiv \mathcal{D}_s\).

\textbf{Action:}
\(\mathcal{A}=\{0,1\}\). At time step \(T\), the policy \(\pi_\theta(a_T\mid s_T)\) outputs a Bernoulli distribution over actions; we set \(a_T=1\) (accept) with probability \(p_\theta(s_T)=\pi_\theta(a_T{=}1\mid s_T)\) and \(a_T=0\) (reject) otherwise.

% \textbf{Action:} $\mathcal{A}$ is the action space, with the action \(a\in\mathcal{A}\) being a binary decision that can take values of either 0 or 1, which determines whether the current intermediate domain is selected ($a=1$) or not ($a=0$) during the policy generation process. The action $a$ is determined probabilistically to be 1 with probability $p$ and 0 with probability $1-p$, where $p$ is the output probability from the policy network. This binary decision constitutes the policy $\pi(a|s)$. After each action, the policy network updates the domain-specific feature representation $\Phi_{T}^i$, resulting in a transition of the state $s$ to ${s}^{\prime}$.

% The decision rule is formally expressed as:
% \begin{equation}
% A = 
% \begin{cases} 
% 1 & \text{if } p \textgreater \theta \\
% 0 & \text{otherwise}
% \end{cases}
% \label{eq:action}
% \end{equation}
% where \(p\) denotes the output probability from the policy network, assessing the suitability of the current domain, and \(\theta\) is a predetermined threshold. 

\textbf{Transition function:} $P: \mathcal{S}\times\mathcal{A}\to\mathcal{S}$ denotes the transition function that defines the moving from current state $s$ to a next state $s^\prime$ after taking action $a$. 
The update rules for $\mathcal{G}_i^{s,T}$ and $\mathcal{G}_i^{r,T}$ depend on the action $a_T$:
\begin{itemize}
    \item If the action is \emph{accept} ($a_T=1$), the current domain $\mathcal{D}_{i_T}$ is appended to the selected path $\mathcal{G}_i^{s,T}$ and removed from the remaining set $\mathcal{G}_i^{r,T}$, i.e. $\mathcal{G}_i^{s,T+1} = \mathcal{G}_i^{s,T} \cup \{\mathcal{D}_{i_T}\}$, $\mathcal{G}_i^{r,{T+1}} = \mathcal{G}_i^{r,T} \setminus \{\mathcal{D}_{i_T}\}$. The previous domain is updated to $\mathcal{D}_{i_T}$, and the counter $N_T$ increases by one.
    \item If the action is \emph{reject} ($a_T=0$), the current domain $\mathcal{D}_{i_T}$ is discarded from the remaining set $\mathcal{G}_i^{r,T}$, while the selected path $\mathcal{G}_i^{s,T}$ stays the same, i.e., $\mathcal{G}_i^{s,T+1} = \mathcal{G}_i^{s,T} $, $\mathcal{G}^r_{T+1} = \mathcal{G}_i^{r,T} \setminus \{\mathcal{D}_{i_T}\}$. The last domain $\mathcal{D}_{i_{T-1}}$ remain unchanged. The counter $N_T$ therefore stays the same.   
\end{itemize}

In both cases, the candidate for the next step, $\mathcal{D}_{i_{T+1}}$, is sampled from the updated remaining set $\mathcal{G}_i^{r,T+1}$.

\textbf{Reward:} 
The reward \(R_T(s, a, s^{\prime})\) is generated through an unsupervised reward mechanism that measures the distance between domain-specific features across various domains. This reward is calculated based on future states and is defined as follows:

% \begin{equation}
% R_{T} = 
% \begin{cases}
% r & 
% \begin{aligned}[t]
% &\text{if } a=1, N_{T-1}+1 \leq N^{*}, \\
% &\quad \mathbb{D}_{ii}^{s^{\prime}} < \mathbb{D}_{it}^{s} \text{ and } \mathbb{D}_{it}^{s^{\prime}} < \mathbb{D}_{it}^{s}
% \end{aligned} \\[1em]

% \min\left( r - \beta \cdot r_{n},\ 0 \right) & 
% \begin{aligned}[t]
% &\text{if } a=1, N_{T-1}+1 > N^{*}, \\
% &\quad \mathbb{D}_{ii}^{s^{\prime}} < \mathbb{D}_{it}^{s} \text{ and } \mathbb{D}_{it}^{s^{\prime}} < \mathbb{D}_{it}^{s}
% \end{aligned} \\[1em]

% -\infty & 
% \begin{aligned}[t]
% &\text{if } a=1,\ \\
% &\quad \mathbb{D}_{ii}^{s^{\prime}} \geq \mathbb{D}_{it}^{s} \text{ or } \mathbb{D}_{it}^{s^{\prime}} \geq \mathbb{D}_{it}^{s}
% \end{aligned} \\[1em]

% 0 & \text{if } a = 0
% \end{cases}
% \label{eq:reward}
% \end{equation}

\begin{equation}
R_{T} = 
\begin{cases}
r &
\begin{aligned}[t]
&{\scriptstyle \mathit{if}\ a=1,\ N_{T-1}+1 \le N^{*},}\\
&{\scriptstyle \mathit{and}\ \bigl(\mathbb{D}_{ii}^{s^{\prime}} < \mathbb{D}_{it}^{s}\ \mathit{and}\ \mathbb{D}_{it}^{s^{\prime}} < \mathbb{D}_{it}^{s}\bigr)}
\end{aligned}
\\[1em]
\min\!\left( r - \beta\, r_{n},\, 0 \right) &
\begin{aligned}[t]
&{\scriptstyle \mathit{if}\ a=1,\ N_{T-1}+1 > N^{*},}\\
&{\scriptstyle \mathit{and}\ \bigl(\mathbb{D}_{ii}^{s^{\prime}} < \mathbb{D}_{it}^{s}\ \mathit{and}\ \mathbb{D}_{it}^{s^{\prime}} < \mathbb{D}_{it}^{s}\bigr)}
\end{aligned}
\\[1em]
-\infty &
\begin{aligned}[t]
&{\scriptstyle \mathit{if}\ a=1\ \mathit{and}\ \bigl(\mathbb{D}_{ii}^{s^{\prime}} \ge \mathbb{D}_{it}^{s}\ \mathit{or}\ \mathbb{D}_{it}^{s^{\prime}} \ge \mathbb{D}_{it}^{s}\bigr)}
\end{aligned}
\\[1em]
0 & {\scriptstyle \mathit{if}\ a=0,}
\end{cases}
\label{eq:reward}
\end{equation}

% \vspace{1em}

\begin{equation}
r = 2\mathbb{D}_{it}^{s} - \mathbb{D}_{ii}^{s^{\prime}} - \mathbb{D}_{it}^{s^{\prime}}, \quad r_n = \frac{N_{T-1} + 1}{N^*},
\label{eq:components}
\end{equation}
where $s^{\prime}$ denotes the subsequent state. The terms $\mathbb{D}_{it}$ and $\mathbb{D}_{ii}$ represent the distances $d(\Phi(\mathcal{D}_{i_T}), \Phi(\mathcal{D}_t))$ and $d(\Phi(\mathcal{D}_{i_T}), \Phi(\mathcal{D}_{i_{T-1}}))$, i.e., the distance between the candidate intermediate domain under consideration and the target domain, and the distance between the last selected intermediate domain on the current path and the candidate intermediate domain, respectively.

This reward encourages the policy to select intermediate domains that shorten the transfer path. A candidate is rewarded only if (i) its distance to the \emph{last selected intermediate domain on the current path} and (ii) its distance to the target are both smaller than the previous last–target distance (from the last selected intermediate domain to the target). In that case, the immediate reward \(r\) in~\eqref{eq:components} is positive and reflects the magnitude of the reduction. If the number of selected domains exceeds \(N^{\ast}\), we subtract a length penalty \(\beta\,r_n\) and cap the total at \(0\), discouraging overly long paths; if either distance condition fails, the reward is set to \(-\infty\), forcing rejection. Choosing not to select \((a=0)\) yields \(0\). Consequently, the policy favors candidates that lie between the last selected domain and the target and tends to stop around \(N^{\ast}\). We use the Wasserstein distance \(d(\cdot,\cdot)\) \cite{villani2009wasserstein}, a standard metric for analyzing and mitigating domain shift~\cite{shen2018wasserstein, redko2020survey, liu2024enhancing}.

\textbf{Discount factor:} A discount \(\gamma\in[0,1)\) balances immediate and long-term rewards. A larger \(\gamma\) favors long-horizon planning along the path, whereas a smaller value emphasizes immediate distance reductions.

In this study, we employ a neural network-based policy generator within the RL framework and optimize it using the classical policy gradient method \cite{silver2014deterministic}. By substituting the reward definition in Equation~(\ref{eq:reward}) and the cumulative return in Equation~(\ref{eq:cumulative_reward}) into the policy gradient formulation in Equation~(\ref{eq:gradient_flow}) detailed in Section \ref{sec:pg}, we obtain the specific form of the gradient $\nabla_\theta J(\theta)$ as
\begin{equation}
\begin{split}
\nabla_\theta J(\theta)=&a \nabla_\theta \log p \sum_{k=T}^{\infty} \gamma^{k-T} R_k(s, a, s^{\prime}) \\
&+ (1-a) \nabla_\theta \log (1-p) \sum_{k=T}^{\infty} \gamma^{k-T} R_k(s, a, s^{\prime}),
\end{split}
\label{eq:gradient}
\end{equation}
where $p$ denotes the probability of selecting the current domain.
% , $\gamma$ is the discount factor, and $a \in \{0,1\}$ is the binary action representing selection ($a=1$) or rejection ($a=0$) of the current domain.

The policy gradient method leverages the advantages of reinforcement learning, allowing for dynamic adjustments to the policy in response to changes in domain-specific features. We adopt a joint training approach for both the feature extractor and the policy generator, as outlined in Algorithm \ref{algr:training}, to achieve simultaneous optimization of the transfer path and prediction outcomes.

\begin{algorithm}[ht]
  \KwIn{Source domain $\mathcal{D}_s$, Target domain $\mathcal{D}_t$, Intermediate domains $\{\mathcal{D}_{i_k}\}_{k=1}^K$, transfer path $h$, Feature Extractor $F$, Invariant network $I$, Specific network $S$, and Policy Generator $P$.}
  \KwOut{Well-trained $\hat{F}, \hat{I}, \hat{S}, \hat{P}$.}
  
  \BlankLine
  \textbf{Initialize:} $F, I, S, P$ with Xavier initialization. \\
  
  \For{$e \leftarrow 1,2,\dots$}{
    \For{$k \leftarrow 1,2,\dots,K$}{
      Shuffle the intermediate domain set. \\
      \ForEach{$\mathcal{D}_{i_k}$ in intermediate domain set}{
        \textbf{Feature Disentanglement:} \\
        \quad Update $(F, I, C)$ using Eq.~(\ref{eq:lmi}) together with classification loss Eq.~(\ref{eq:ce}) or regression loss Eq.~(\ref{eq:mse}). \\
        \quad Update $(F, S)$ using Eq.~(\ref{eq:lms}). \\[0.5ex]
        
        \textbf{Policy Generation:} \\
        \quad Update transfer path $h$ according to action $a$. \\
        \quad Compute one-step reward using Eq.~(\ref{eq:reward}). \\
      }
      \textbf{Cumulative Reward:} \\
      \quad Compute cumulative reward using Eq.~(\ref{eq:cumulative_reward}). \\
    }
    \textbf{Policy Gradient Ascent:} \\
    \quad Compute the mean cumulative reward. \\
    \quad Update $P$ using Eq.~(\ref{eq:gradient}). \\
  }
  
  \caption{Joint training algorithm for feature disentanglement and policy generation.}
  \label{algr:training}
\end{algorithm}

\section{Experiment Results}
\label{sec:experiment}

\subsection{Datasets and Experimental Configurations}

% We evaluate our method on both simple scenarios—such as handwritten digit recognition with Rotated MNIST \cite{nishida2023zero}—and complex real-world tasks, including medical image classification with Alzheimer’s Disease Neuroimaging Initiative (ADNI) dataset \cite{petersen2010alzheimer} and battery capacity estimation under charging–discharging cycles dataset \cite{zhou2020fast}.

We evaluate the method on three datasets spanning synthetic and real-world settings: (1) \textit{Rotated MNIST} \cite{nishida2023zero}, which simulates gradual visual shift via rotation; (2) \textit{Alzheimer’s Disease Neuroimaging Initiative (ADNI)} \cite{petersen2010alzheimer}, representing high-dimensional medical imaging with age-related domain shift; and (3) an \textit{IoT battery telemetry} dataset \cite{zhou2020fast} for capacity prediction under process-driven drift across charging–discharging cycles. Together, these benchmarks allow us to evaluate both classification and regression performance under continuous domain evolution.

The ADNI dataset provides longitudinal MRI scans widely used for studying Alzheimer’s disease progression. We preprocess the 3D MRI scans into 2D slices and normalize them to the range [0,1]. Patients aged 50–70 (190 samples) are taken as the source domain, while six older age groups (70–92, 50 samples each) are treated as intermediate domains. The task involves classifying the image into one of five possible disease categories: Alzheimer's Disease (AD), Cognitive Normal (CN), Early Mild Cognitive Impairment (EMCI), Late Mild Cognitive Impairment (LMCI), and Significant Memory Concern (SMC). For feature extraction, we employ a pre-trained VGG16 model, which produces $512 \times 4 \times 4$ feature maps.

The battery dataset consists of laboratory pulse-test telemetry mimicking an IoT battery-management (BMS) setting, recording voltage–capacity pairs of lithium-ion cells at different states of charge (SoC). The source domain corresponds to 5\% SoC, while nine intermediate domains from 10\% to 50\% SoC are used, each with 67 samples. Since capacity is a continuous variable, this task is formulated as regression and evaluated using the mean squared error (MSE).

The Rotated MNIST dataset is a variant of MNIST with rotated digit images to simulate gradual domain shifts. We construct six domains corresponding to rotation angles of $0^\circ$, $18^\circ$, $36^\circ$, $54^\circ$, $72^\circ$, and $90^\circ$. The unrotated dataset ($0^\circ$) serves as the source domain, and the rotated datasets serve as intermediate domains. Each domain contains 1000 samples across ten digit classes, and the task is standard digit classification.

\begin{table*}[htbp]
\caption{{\textbf{Performance comparison across three datasets with complementary metrics (mean$\pm$std over multiple seeds).}
We report Accuracy, Macro-F1, Precision, and Recall for RotMNIST/ADNI, and MSE/MAE/RMSE for Battery (lower is better).
The best results are \textbf{bolded} and the second-best are \underline{underlined}.
Standard deviations are shown in gray as subscripts. All baselines are reproduced under the same protocol to obtain complementary metrics.}}
\begin{center}
\scriptsize
\setlength{\tabcolsep}{5pt}
\newcommand{\sd}[1]{{\color{gray}$_{\scriptscriptstyle\pm#1}$}}
\begin{tabular}{l|cccc|cccc|ccc}
\toprule
\multirow{2}{*}{\textbf{Method}} &
\multicolumn{4}{c|}{\textbf{RotMNIST} ($\uparrow$)} &
\multicolumn{4}{c|}{\textbf{ADNI} ($\uparrow$)} &
\multicolumn{3}{c}{\textbf{Battery} ($\downarrow$)} \\
& Acc & Macro-F1 & Prec & Rec & Acc & Macro-F1 & Prec & Rec & MSE & MAE & RMSE \\
\midrule
\multicolumn{12}{l}{\textit{Classical GDA Methods}}\\
EAML \cite{liu2020learning}                 & 70.4\sd{0.8} & 70.1\sd{0.7} & 70.6\sd{0.8} & 70.2\sd{0.9} & 68.3\sd{1.0} & 59.2\sd{1.2} & 63.1\sd{1.1} & 58.0\sd{1.3} & 0.0329\sd{0.0015} & 0.145\sd{0.008} & 0.1814\sd{0.0042} \\
AGST \cite{zhou2022active}                  & 76.2\sd{1.1} & 75.8\sd{1.0} & 76.5\sd{1.2} & 75.9\sd{1.1} & 57.3\sd{1.5} & 48.5\sd{1.8} & 51.2\sd{1.6} & 47.9\sd{1.9} & 0.0436\sd{0.0022} & 0.165\sd{0.011} & 0.2088\sd{0.0051} \\
Gradual ST \cite{kumar2020understanding}    & 87.9\sd{0.5} & 87.5\sd{0.6} & 88.2\sd{0.5} & 87.7\sd{0.7} & 64.5\sd{0.9} & 55.6\sd{1.1} & 60.4\sd{1.0} & 54.2\sd{1.2} & 0.0575\sd{0.0028} & 0.185\sd{0.013} & 0.2398\sd{0.0062} \\
CDOT \cite{ortiz2019cdot}                   & 75.6\sd{0.9} & 75.2\sd{1.0} & 76.1\sd{0.8} & 75.4\sd{0.9} & 82.6\sd{0.7} & 74.8\sd{0.9} & 78.5\sd{0.8} & 73.6\sd{1.0} & 0.0389\sd{0.0018} & 0.155\sd{0.009} & 0.1972\sd{0.0048} \\
CMA \cite{hoffman2014continuous}            & 65.3\sd{1.2} & 64.9\sd{1.1} & 65.5\sd{1.3} & 65.1\sd{1.2} & 55.4\sd{1.4} & 46.1\sd{1.7} & 49.3\sd{1.5} & 45.5\sd{1.8} & 0.0253\sd{0.0012} & 0.125\sd{0.007} & 0.1591\sd{0.0035} \\
W\text{-}MPOT \cite{liu2024enhancing}       & 89.1\sd{0.6} & 88.9\sd{0.7} & 89.4\sd{0.5} & 88.8\sd{0.6} & 88.3\sd{0.6} & 82.1\sd{0.8} & 85.0\sd{0.7} & 81.2\sd{0.9} & 0.0185\sd{0.0008} & 0.105\sd{0.004} & 0.1360\sd{0.0021} \\
CIDA \cite{wang2020continuously}            & 85.7\sd{0.7} & 85.5\sd{0.8} & 86.0\sd{0.7} & 85.4\sd{0.9} & 73.6\sd{1.1} & 65.4\sd{1.3} & 69.8\sd{1.2} & 64.1\sd{1.4} & 0.0192\sd{0.0009} & 0.108\sd{0.005} & 0.1386\sd{0.0023} \\
GOAT \cite{he2024gradual}                   & 90.9\sd{0.5} & 90.6\sd{0.5} & 91.1\sd{0.4} & 90.7\sd{0.5} & 88.8\sd{0.5} & 83.0\sd{0.7} & 85.8\sd{0.6} & 82.2\sd{0.8} & 0.0141\sd{0.0005} & 0.094\sd{0.003} & 0.1187\sd{0.0016} \\
GGF \cite{zhuang2024gradual}                & 91.8\sd{0.4} & 91.5\sd{0.4} & 92.0\sd{0.4} & 91.6\sd{0.4} & 89.6\sd{0.4} & 84.1\sd{0.6} & 86.9\sd{0.5} & 83.4\sd{0.7} & 0.0138\sd{0.0004} & 0.093\sd{0.003} & 0.1175\sd{0.0015} \\
\midrule
\multicolumn{12}{l}{\textit{RL-based GDA Methods}}\\
SDG \cite{liu2019reinforced}                & 89.8\sd{0.5} & 89.6\sd{0.6} & 90.1\sd{0.5} & 89.5\sd{0.6} & 80.5\sd{0.8} & 73.2\sd{1.0} & 77.6\sd{0.9} & 71.8\sd{1.1} & 0.0173\sd{0.0007} & 0.102\sd{0.004} & 0.1315\sd{0.0019} \\
GRADIENT \cite{huang2022curriculum}         & 90.2\sd{0.4} & 90.0\sd{0.5} & 90.5\sd{0.4} & 90.1\sd{0.5} & 88.4\sd{0.6} & 81.5\sd{0.7} & 84.2\sd{0.6} & 80.7\sd{0.8} & 0.0145\sd{0.0005} & 0.095\sd{0.003} & 0.1204\sd{0.0015} \\
CLEAS \cite{gao2022efficient}               & 92.8\sd{0.4} & 92.6\sd{0.5} & 93.0\sd{0.4} & 92.7\sd{0.5} & 86.1\sd{0.7} & 78.9\sd{0.9} & 82.1\sd{0.8} & 77.5\sd{1.0} & 0.0148\sd{0.0006} & 0.097\sd{0.003} & 0.1217\sd{0.0016} \\
RCL \cite{xu2018reinforced}                 & 91.5\sd{0.5} & 91.3\sd{0.6} & 91.7\sd{0.5} & 91.4\sd{0.6} & 89.3\sd{0.5} & 83.4\sd{0.8} & 86.5\sd{0.6} & 82.1\sd{0.9} & \underline{0.0132}\sd{0.0003} & \underline{0.091}\sd{0.002} & \underline{0.1149}\sd{0.0013} \\
ReDS \cite{liu2025reinforced}               & \underline{93.4}\sd{0.2} & \underline{93.2}\sd{0.3} & \underline{93.6}\sd{0.2} & \underline{93.3}\sd{0.3} & \underline{90.5}\sd{0.3} & \underline{85.2}\sd{0.6} & \underline{87.8}\sd{0.5} & \underline{84.3}\sd{0.7} & 0.0142\sd{0.0003} & 0.095\sd{0.002} & 0.1192\sd{0.0013} \\
\midrule
\textbf{Ours} &
\textbf{94.3}\sd{0.2}  &
\textbf{94.1}\sd{0.2}  &
\textbf{94.5}\sd{0.2}  &
\textbf{94.2}\sd{0.2}  &
\textbf{93.9}\sd{0.2}  &
\textbf{90.1}\sd{0.4}  &
\textbf{91.5}\sd{0.3}  &
\textbf{89.4}\sd{0.5}  &
\textbf{0.0093}\sd{0.0002}  &
\textbf{0.075}\sd{0.002}  &
\textbf{0.0964}\sd{0.0010}  \\
\bottomrule
\end{tabular}
\label{table:prediction}
\end{center}
\end{table*}

% \begin{table}[htbp]
% \caption{\textbf{Performance comparison across three datasets. Improvements of our method over the second-best approach are highlighted in \textcolor{blue}{blue}.}}
% \begin{center}
% \begin{tabular}{lccc}
% \toprule
% \textbf{Method} &  \textbf{RotMNIST~($\uparrow$)} & \textbf{ADNI~($\uparrow$)} & \textbf{Battery~($\downarrow$)} \\
% \midrule
% \multicolumn{4}{l}{\textit{Classical GDA Methods}}\\
% EAML \cite{liu2020learning} & 70.4 & 68.3 & 0.0329 \\
% AGST \cite{zhou2022active} & 76.2 & 57.3 & 0.0436 \\
% Gradual ST \cite{kumar2020understanding} & 87.9 & 64.5 & 0.0575 \\
% CDOT \cite{ortiz2019cdot} & 75.6 & 82.6 & 0.0389 \\
% CMA \cite{hoffman2014continuous} & 65.3 & 55.4 & 0.0253 \\
% W\text{-}MPOT \cite{liu2024enhancing} & 89.1 & 88.3 & 0.0185 \\
% CIDA \cite{wang2020continuously} & 85.7 & 73.6 & 0.0192 \\
% \midrule
% \multicolumn{4}{l}{\textit{RL-based GDA Methods}}\\
% SDG \cite{liu2019reinforced} & 89.8 & 80.5 & 0.0173 \\
% GRADIENT \cite{huang2022curriculum} & 90.2 & 88.4 & 0.0145 \\
% CLEAS \cite{gao2022efficient} & {92.8} & 86.1 & 0.0148 \\
% RCL \cite{xu2018reinforced} & 91.5 & {89.3} & \underline{0.0132} \\
% ReDS \cite{liu2025reinforced} &  \underline{93.4} & \underline{90.5} & {0.0142} \\
% \midrule
% \textbf{Ours} & \textbf{94.3} {\color{blue}(+0.9)} & \textbf{93.9} {\color{blue}(+3.4)} & \textbf{0.0093} {\color{blue}($-0.0039$)} \\
% \bottomrule
% \end{tabular}
% \label{table:prediction}
% \end{center}
% \end{table}

\subsection{{Performance Comparison with Baselines}}

Table~\ref{table:prediction} summarizes the performance of all methods on three benchmarks. For the two classification tasks (RotMNIST and ADNI), we report Accuracy together with Macro-F1/Precision/Recall; for the Battery regression task, we report MSE/MAE/RMSE (lower is better). All results are averaged over three random seeds, with standard deviations shown as gray subscripts. We group prior work into \emph{classical GDA} methods (upper block) and \emph{RL-based GDA} methods (lower block), and reproduce all baselines under the same protocol for a fair comparison.

Overall, our method achieves the best performance across all datasets and metrics. On RotMNIST, our approach reaches 94.3\% accuracy and also yields consistently strong Macro-F1/Precision/Recall, outperforming both classical and RL-based baselines. More importantly, the gains are more pronounced on the two real-world tasks. On ADNI, our method improves accuracy from the best prior result of 90.5\% (ReDS) to 93.9\%, and the improvements are also reflected in complementary metrics (Macro-F1/Precision/Recall), indicating that the gain is not tied to a single metric. On Battery, our method reduces error consistently across MSE/MAE/RMSE, achieving an MSE of 0.0093 compared to 0.0132 for the strongest baseline (RCL). 

We also observe that RL-based GDA methods (lower block) generally outperform classical GDA methods (upper block), supporting the use of sequential decision-making for gradual adaptation. Beyond this overall trend, our results show that carefully designed label-free rewards and transfer-path learning can further improve both accuracy and stability, leading to the strongest target performance across all three benchmarks.

\subsection{Performance Evaluation across Varying Base Models}

\begin{table}[t]
\centering
\caption{\textbf{Robustness across backbones.} Performance of three base models with and without our gradual domain adaptation (GDA) framework. ``Vanilla'' denotes direct source-to-target transfer without adaptation, while ``Ours'' applies our full GDA method. Absolute improvements from applying GDA are shown in \textcolor{blue}{blue}.}
\label{tab:base_models_cda}
\begin{tabular}{llll}
\toprule
\textbf{Model} & \textbf{RotMNIST~($\uparrow$)} & \textbf{ADNI~($\uparrow$)} & \textbf{Battery~($\downarrow$)} \\
\midrule
BT (Vanilla)     & 49.2 & 43.7 & 0.3845 \\
BT ({Ours})         & 94.3 \textcolor{blue}{(+45.1)} & 92.9 \textcolor{blue}{(+49.2)} & 0.0093 \textcolor{blue}{($-$0.3752)} \\
\midrule
ViT-B (Vanilla)  & 56.1 & 52.6 & 0.2671 \\
ViT-B ({Ours})      & 95.7 \textcolor{blue}{(+39.6)} & 94.5 \textcolor{blue}{(+41.9)} & 0.0082 \textcolor{blue}{($-$0.2589)} \\
\midrule
ViT-L (Vanilla)  & 58.4 & 56.8 & 0.2148 \\
ViT-L ({Ours})      & 96.5 \textcolor{blue}{(+38.1)} & 95.8 \textcolor{blue}{(+39.0)} & 0.0074 \textcolor{blue}{($-$0.2074)} \\
\bottomrule
\end{tabular}
\end{table}

To further examine the robustness of our approach, we evaluate different backbone architectures for the feature extractor (and use the same backbone family for the policy representation when applicable). In addition to a lightweight Base Transformer (BT), we consider ViT-B (\emph{ViT-Base-Patch16-224}) and ViT-L (\emph{ViT-Large-Patch16-224}). Our BT is designed to be efficient, consisting of two Transformer encoder layers with a hidden size of 256, whereas ViT-B and ViT-L are substantially larger (e.g., ViT-B uses twelve encoder layers with hidden size 768). In our implementation, we insert a linear projection layer before each backbone to map inputs to the required dimension.

We compare two settings: \emph{Vanilla}, where the model is trained on the labeled source domain and evaluated directly on the target domain without adaptation, and \emph{Ours}, where our full gradual domain adaptation (GDA) framework is applied.

As shown in Table~\ref{tab:base_models_cda}, the \emph{Vanilla} setting performs poorly under unsupervised source-to-target transfer. For example, BT attains only 49.2\% accuracy on RotMNIST and 43.7\% on ADNI, and yields a large error of 0.3845 on Battery. Even with stronger backbones (ViT-B/ViT-L), direct transfer remains unreliable, indicating that large distribution shifts cannot be handled effectively without adaptation.

In contrast, applying our GDA framework yields dramatic and consistent improvements across all backbones. On RotMNIST, GDA improves accuracy by +38.1 to +45.1 points; on ADNI, the gains range from +39.0 to +49.2 points. For the Battery regression task, GDA reduces MSE by large margins for all models (e.g., from 0.3845 to 0.0093 for BT, and down to 0.0074 with ViT-L). These results demonstrate that our method effectively bridges source--target gaps and is robust to the choice of backbone.

Finally, while larger backbones (ViT-B/ViT-L) achieve slightly better final performance than BT under GDA, they also require substantially higher computation. Given the practical need for efficiency, we adopt BT as the default backbone in subsequent experiments, as it offers a favorable balance between computational cost and performance while still clearly validating the effectiveness of our GDA framework.

\subsection{{Discrepancy Metrics for Reward Design}}
\label{sec:metric_ablation}

Our framework uses a label-free discrepancy measure to construct rewards for transfer-path learning. Since the reward signal directly drives policy optimization, the choice of discrepancy metric is important. We therefore evaluate Wasserstein distance against computationally efficient alternatives (Cosine similarity and Euclidean distance) and a widely used kernel-based measure (MMD).

\begin{table}[t]
\centering
\scriptsize
\caption{{\textbf{Ablation on reward discrepancy metrics.} We compare computationally efficient alternatives against Wasserstein for reward construction.}}
\label{tab:distance_ablation}
\setlength{\tabcolsep}{8pt}
\begin{tabular}{l|ccc}
\toprule
\textbf{Reward Metric} & \textbf{RotMNIST ($\uparrow$)} & \textbf{ADNI ($\uparrow$)} & \textbf{Battery ($\downarrow$)} \\
\midrule
Cosine Similarity & 91.2 & 88.5 & 0.0152 \\
Euclidean Distance & 90.8 & 87.9 & 0.0160 \\
MMD & 93.0 & 91.2 & 0.0115 \\
\textbf{Wasserstein (Ours)} & \textbf{94.3} & \textbf{93.9} & \textbf{0.0093} \\
\bottomrule
\end{tabular}
\vspace{-0.4em}
\end{table}

As shown in Table~\ref{tab:distance_ablation}, Cosine and Euclidean distances, while simple and efficient, lead to clear performance drops across all datasets, suggesting that pointwise distances provide an insufficient reward signal under substantial distribution shifts. MMD improves over Cosine/Euclidean but still underperforms Wasserstein on all benchmarks. We attribute this to two factors: (i) MMD is sensitive to kernel and bandwidth choices under severe or multi-modal shifts, which can produce less stable candidate rankings; and (ii) Wasserstein (approximated with Sinkhorn iterations) better captures distributional geometry, providing a more discriminative and rank-consistent signal for sequential path decisions.

Regarding computational overhead in resource-constrained IoT settings, the additional cost of Wasserstein is incurred primarily during \emph{training and transfer-path search}, which can be executed periodically on an edge server or in the cloud. After training, inference on the device uses the resulting adapted model and requires only standard forward passes, introducing no RL overhead. In practice, the consistent gains of Wasserstein in Table~\ref{tab:distance_ablation} translate into more reliable target performance, reducing the need for repeated adaptation attempts and supporting a favorable performance--cost trade-off for deployment.

\subsection{{Analysis of Computational Complexity}}
\label{sec:complexity_analysis}

We analyze the computational complexity of our framework and empirically quantify its training cost. Overall, our method introduces only moderate additional overhead compared to standard gradual domain adaptation pipelines. The dominant computation remains the backbone feature extractor (forward/backward optimization), while the RL policy network is lightweight and its forward-pass cost is negligible relative to the backbone.

From a theoretical perspective, let $C_{\text{backbone}}$ denote the FLOPs of one backbone forward/backward update. The main extra cost arises from computing discrepancy-based rewards over a candidate pool during transfer-path learning. Suppose at each selection step we evaluate $K$ candidate intermediate domains using batches of size $B$ and feature dimension $d$. When using Sinkhorn-approximated Wasserstein distance, the reward computation introduces an additional cost of
\begin{equation}
O\!\left(K \cdot N_{\text{iter}} \cdot B^2 \cdot d\right),
\end{equation}
where $N_{\text{iter}}$ is the number of Sinkhorn iterations. The policy-gradient update contributes $O(T\cdot C_{\text{policy}})$ over $T$ updates, where $C_{\text{policy}} \ll C_{\text{backbone}}$ in our implementation.

To complement this analysis with real measurements, Table~\ref{tab:complexity} reports wall-clock training time, estimated FLOPs per epoch, and relative overhead measured on ADNI using an NVIDIA RTX~3090 with a Base Transformer (BT) backbone. Compared to the strongest baseline (ReDS), incorporating the Wasserstein reward increases end-to-end training cost by $\sim1.28\times$ (45.2s $\rightarrow$ 58.1s per epoch), while the total computation remains dominated by backbone training. This additional overhead is incurred only during transfer-path learning and corresponds to the extra reward computation, yet it yields clear accuracy gains as shown in Table~\ref{tab:distance_ablation}, resulting in a favorable performance--cost trade-off in practice.

Finally, our RL policy is only used during training to discover the transfer path/schedule. At test time, the deployed model performs standard forward passes on the target domain and incurs no RL overhead, making inference cost comparable to prior methods under the same backbone.

\begin{table*}[t]
\centering
\scriptsize
\caption{{\textbf{Empirical training cost, FLOPs, and relative overhead.} Measured on ADNI with an NVIDIA RTX 3090 using a Base Transformer (BT) backbone. FLOPs are estimated per training epoch. ``Overhead'' is relative to the strongest baseline (ReDS).}}
\label{tab:complexity}
\setlength{\tabcolsep}{5pt}
\newcommand{\sd}[1]{{\color{gray}$_{\scriptscriptstyle\pm#1}$}}
\begin{tabular}{l|cccc}
\toprule
\textbf{Method} & \textbf{Train time / epoch (s)} & \textbf{FLOPs / epoch (G)} & \textbf{Total train time (hrs)} & \textbf{Relative Overhead} \\
\midrule
\underline{Strongest Baseline (ReDS)} & \underline{45.2}\sd{0.3} & \underline{12.4} & \underline{2.51} & 1.00$\times$ \\
Ours (Cosine reward) & 47.9\sd{0.4} & 13.1 & 2.66 & 1.06$\times$ \\
Ours (MMD reward) & 52.4\sd{0.5} & 14.8 & 2.91 & 1.16$\times$ \\
\midrule
\textbf{Ours (Wasserstein reward)} &
\textbf{58.1}\sd{0.6} &
\textbf{15.2} &
\textbf{3.22} &
\textbf{1.28$\times$} \\
\bottomrule
\end{tabular}
\vspace{-0.4em}
\end{table*}

\subsection{{Analysis on Source-Anchored Reward Design}}
\label{sec:global_anchor}

Our default reward design relies on \emph{local} transitions, i.e., it measures the discrepancy between the current (last selected) domain and each candidate domain. This design matches the stepwise nature of gradual adaptation: favoring smooth transitions helps avoid abrupt distribution jumps that can destabilize self-training and exacerbate error accumulation. In addition, our framework includes implicit regularization mechanisms---such as feature disentanglement and the path-length prior---that help preserve label-relevant semantics during adaptation.

However, local discrepancies alone may allow multiple plausible next steps, and a sequence of locally optimal decisions can gradually drift away from the source-label structure. To further stabilize transfer-path learning, we augment the reward with a \emph{source-anchored} term that uses the source domain as a global reference:
\begin{equation}
r_{\text{anchor}}
=
-\alpha \, d(\mathcal{D}_{\text{last}}, \mathcal{D}_{\text{cand}})
-(1-\alpha)\, d(\mathcal{D}_{\text{src}}, \mathcal{D}_{\text{cand}}),
\end{equation}
where $\alpha$ balances local smoothness and global anchoring.

Table~\ref{tab:anchor_ablation} compares the original local-only reward with the proposed local+global anchoring. Incorporating the source anchor consistently improves performance across all three benchmarks and, importantly, reduces variance across random seeds. These results suggest that a global reference can stabilize transfer-path learning and mitigate semantic drift, especially when intermediate candidates are noisy or ambiguous.

\begin{table}[t]
\centering
\scriptsize
\caption{{\textbf{Ablation on source-anchored reward design.} We compare local-only reward vs.\ local+global anchoring. Standard deviations are reported across 5 random seeds.}}
\label{tab:anchor_ablation}
\newcommand{\sd}[1]{{\color{gray}$_{\scriptscriptstyle\pm#1}$}}
\setlength{\tabcolsep}{8pt}
\begin{tabular}{l|ccc}
\toprule
\textbf{Reward Design} & \textbf{RotMNIST ($\uparrow$)} & \textbf{ADNI ($\uparrow$)} & \textbf{Battery ($\downarrow$)} \\
\midrule
Local-only & 94.3\sd{0.25} & 93.9\sd{0.28} & 0.0093\sd{0.0003} \\
\textbf{Local+Global Anchor} & \textbf{94.5}\sd{0.12} & \textbf{94.2}\sd{0.15} & \textbf{0.0089}\sd{0.0001} \\
\bottomrule
\end{tabular}
\vspace{-0.4em}
\end{table}

\subsection{Analysis of Optimal Path Length}

\begin{table}[t]
\centering
\caption{\textbf{Effect of different values of $N^*$ on Rotated MNIST, ADNI, and Battery.} }
\label{tab:nstar_effect}
\begin{tabular}{lccc}
\toprule
\textbf{Setting} & \textbf{RotMNIST}~($\uparrow$) & \textbf{ADNI}~($\uparrow$) & \textbf{Battery}~($\downarrow$) \\
                 & ($N^*=2$)         & ($N^*=1$)     & ($N^*=2$) \\
\midrule
w/o $N$ & 93.4 & 90.5 & 0.0142 \\
$N=1$   & 92.7 & \textbf{92.9} & 0.0186 \\
$N=2$   & \textbf{94.3} & 91.8 & \textbf{0.0093} \\
$N=3$   & 93.2 & 89.4 & 0.0172 \\
$N=4$   & 92.9 & 88.3 & 0.0188 \\
\bottomrule
\end{tabular}
\end{table}

\begin{figure}[ht]
	\begin{center}
		\centerline{\includegraphics[width=0.9\columnwidth]{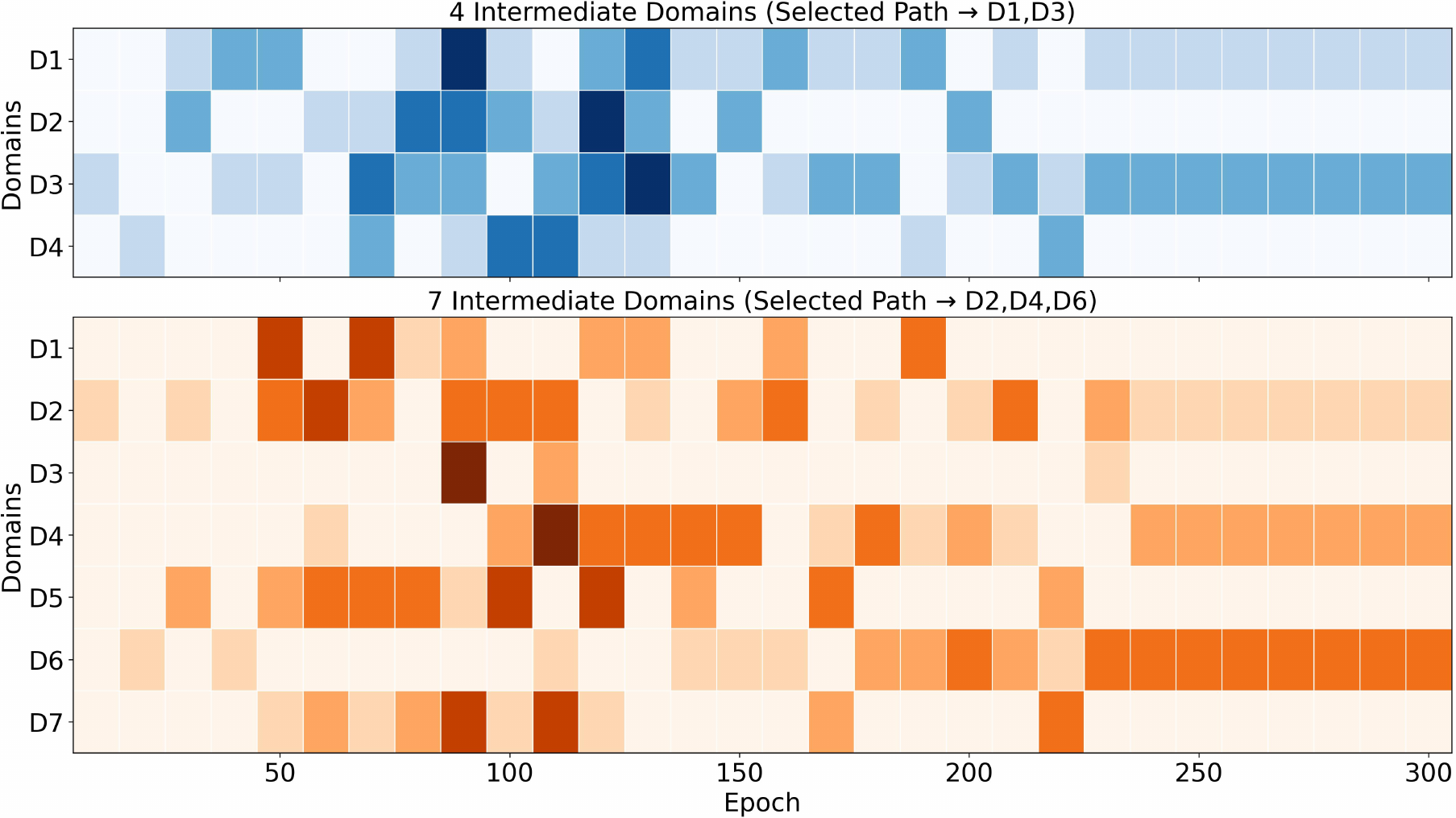}}
		\caption{\textbf{Visualization of domain selection during rotated MNIST training.} Each row denotes an intermediate domain and each column represents ten epochs. Color intensity indicates the selection order. The model gradually converges to the optimal set of domains ($N^*=2$ in the upper panel, $N^*=3$ in the lower panel).}
		\label{fig:path}
	\end{center}
 \vspace{-0.5cm}
\end{figure}

We set the number of candidate intermediate domains to four and evaluate different values of $N$ across the three datasets. According to Equation~(\ref{eq:optimal_t}), the theoretically optimal values are $N^*=2$ for Rotated MNIST, $N^*=1$ for ADNI, and $N^*=2$ for Battery. The row \emph{w/o $N$} corresponds to the variant without incorporating the $N^*$ prior, i.e., by removing the second term in the reward function Equation~(\ref{eq:reward}).

From Table~\ref{tab:nstar_effect}, we observe that performance is consistently maximized when $N$ is set to the computed $N^*$. On Rotated MNIST, accuracy peaks at 94.3\% with $N=2$, while on ADNI the best result of 92.9\% is obtained with $N=1$. Similarly, on the Battery dataset the lowest MSE of 0.0093 is achieved with $N=2$. In contrast, mismatched values of $N$ not only fail to improve performance but may even degrade it compared to the \emph{w/o $N$} baseline. This indicates that choosing too few intermediate domains underutilizes the available domain information, while choosing too many introduces noise and error accumulation. Overall, these results validate the effectiveness of incorporating the theoretically derived $N^*$ as prior knowledge into the reward function. It guides the policy to learn transfer paths of appropriate length, leading to more stable and accurate adaptation across both classification and regression tasks.

To further understand how the model arrives at these optimal selections, we visualize the evolution of domain choices during training. Figure~\ref{fig:path} illustrates the dynamics of domain selection during training on the rotated MNIST dataset. Each row corresponds to a candidate intermediate domain, while each column denotes one training epoch, visualized every ten epochs. Color intensity encodes the order of selection within each epoch, with lighter shades representing earlier choices and darker shades indicating later selections. The upper panel presents the case where four intermediate domains (D1--D4) are considered, corresponding to rotations of 18$^\circ$, 36$^\circ$, 54$^\circ$, and 72$^\circ$, respectively. The target domain is fixed at 90$^\circ$, and the source domain is 0$^\circ$. In this setting, the optimal number of domains $N^*$ is calculated as 2. The lower panel shows a complementary configuration with seven candidate domains, spanning from 18$^\circ$ to 126$^\circ$, and a target domain at 144$^\circ$, again with 0$^\circ$ as the source. Here, the optimal number of domains is $N^*=3$.  

From the visualizations, it can be observed that in the early training stages the model explores a broader range of domains. Around 150 epochs, the selection begins to stabilize, and the model consistently selects only the optimal number of domains. As training proceeds, the process gradually converges, eventually yielding stable and consistent domain choices that precisely match the theoretically optimal number.

\subsection{Visualization of the Extracted Features}

\begin{figure}[ht]
	\begin{center}
		\centerline{\includegraphics[width=0.9\columnwidth]{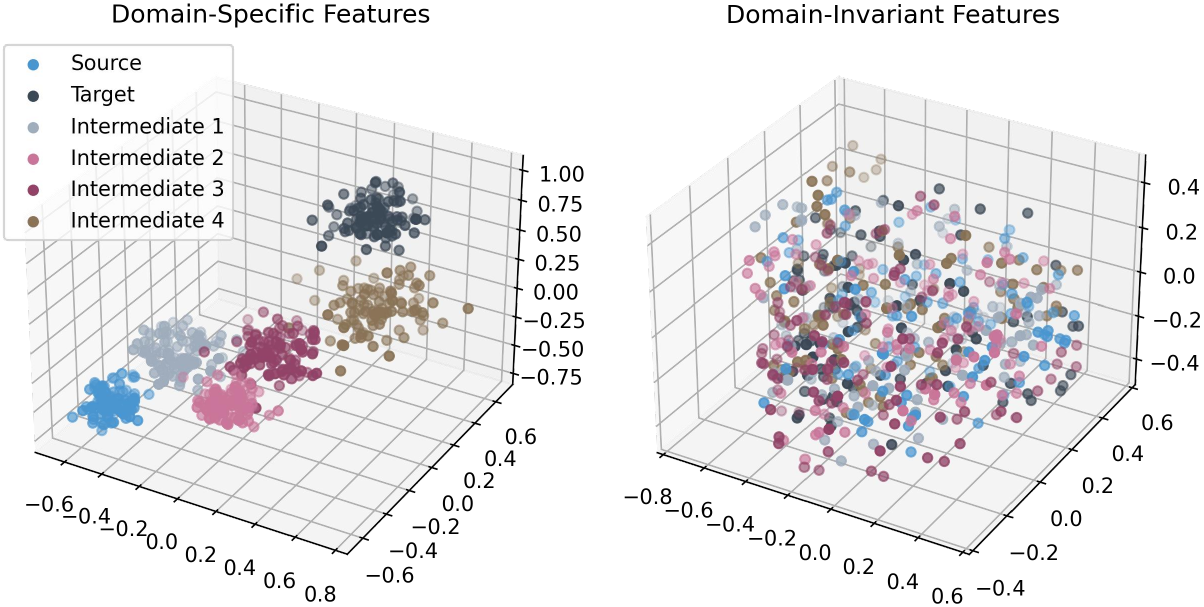}}
		\caption{\textbf{Visualizations of the domain-specific and domain-invariant features.} This image was generated using the t-SNE \cite{sejourne2021large} method and visualized by reducing the dimensions to three. Different colors represent different domains.}
		\label{fig:feature}
	\end{center}
 \vspace{-0.5cm}
\end{figure}

To further demonstrate the effect of our feature disentanglement strategy, we visualize the Rotated MNIST dataset using t-SNE \cite{sejourne2021large}. Specifically, we plot features extracted by the domain-specific and domain-invariant networks for the source domain ($0^\circ$), intermediate domains ($18^\circ, 36^\circ, …$), and the target domain ($90^\circ$). As shown in Figure~\ref{fig:feature}, the domain-specific network captures distinct, smoothly evolving clusters for each rotation, revealing a continuity that supports gradual domain transfer. In contrast, the domain-invariant network produces a more unified distribution across domains, indicating successful extraction of rotation-invariant features. These results highlight the role of our mutual-information objective in promoting consistent feature representations despite domain shifts.

\subsection{Sensitivity Analysis of Key Hyperparameters}
\label{sec:sensitivity}

We further study the sensitivity of the key hyperparameters in the proposed framework. Specifically, we examine the path-length penalty weight $\beta$ in Eq.~(\ref{eq:reward}) and the discount factor $\gamma$ in the policy optimization. For each parameter, we vary its value while fixing the others to the default settings used in the main experiments.

Table~\ref{tab:sensitivity} summarizes the results. Overall, the proposed method remains stable across a moderate range of hyperparameter values. For the path-length penalty weight $\beta$, very small values provide insufficient regularization on overly long transfer paths, while overly large values may over-penalize domain exploration and lead to excessively short paths. As a result, moderate values achieve the best trade-off. For the discount factor $\gamma$, small values emphasize immediate rewards and weaken long-horizon planning, whereas overly large values may make policy optimization less stable. We observe that intermediate values consistently yield the best performance.

These results suggest that the proposed framework is not highly sensitive to hyperparameter choices, as long as they are selected within a reasonable range. In practice, moderate settings provide the most reliable performance across all three datasets.

\begin{table}[htbp]
\caption{\textbf{Sensitivity analysis of key hyperparameters.}
We vary one hyperparameter at a time while keeping the others fixed to the default settings used in the main experiments. For RotMNIST and ADNI, we report Accuracy (\%); for Battery, we report MSE (lower is better). The best results in each block are \textbf{bolded}.}
\begin{center}
\scriptsize
\setlength{\tabcolsep}{6pt}
\begin{tabular}{l|c|c|c}
\toprule
\textbf{Setting} & \textbf{RotMNIST} ($\uparrow$) & \textbf{ADNI} ($\uparrow$) & \textbf{Battery} ($\downarrow$) \\
\midrule
\multicolumn{4}{l}{\textit{Path-length penalty weight $\beta$}}\\
$\beta=0.25$ & 93.5 & 93.1 & 0.0105 \\
$\beta=0.50$ & 94.0 & 93.6 & 0.0098 \\
$\beta=1.00$ & \textbf{94.3} & \textbf{93.9} & \textbf{0.0093} \\
$\beta=2.00$ & 93.9 & 93.4 & 0.0097 \\
$\beta=4.00$ & 93.2 & 92.8 & 0.0109 \\
\midrule
\multicolumn{4}{l}{\textit{Discount factor $\gamma$}}\\
$\gamma=0.50$ & 93.6 & 93.0 & 0.0102 \\
$\gamma=0.70$ & 94.1 & 93.6 & 0.0096 \\
$\gamma=0.90$ & \textbf{94.3} & \textbf{93.9} & \textbf{0.0093} \\
$\gamma=0.95$ & 94.2 & 93.7 & 0.0094 \\
$\gamma=0.99$ & 93.8 & 93.3 & 0.0099 \\
\bottomrule
\end{tabular}
\label{tab:sensitivity}
\end{center}
\end{table}

\subsection{Ablation Study}

\begin{table}[htbp]
\caption{\textbf{Ablation Study for the model Structure.}}
\begin{center}
\begin{tabular}{ccc|c}
 \toprule
% \hline
\textbf{\makecell{Classification\\ Model}} & \textbf{\makecell{Feature\\ Disentanglement}} & \textbf{\makecell{Policy \\ Generation}} & \textbf{Accuracy}  \\
\midrule
\cmark & \xmark&\xmark & 43.7\\
\cmark & \cmark &\xmark & 61.8\\
\cmark & \cmark & \cmark & \textbf{92.9}\\

\bottomrule 
\end{tabular}
\label{table:model}
\end{center}
\end{table}

We conduct an ablation study on the ADNI dataset to evaluate the contribution of each component in our framework, as summarized in Table~\ref{table:model}. The baseline setting (\emph{Classification Model}) refers to fine-tuning the backbone on the source domain and directly testing on the target domain without any adaptation, which yields only 43.7\% accuracy. Adding \emph{Feature Disentanglement}, where we explicitly separate domain-specific and domain-invariant features across all intermediate domains, significantly improves the accuracy to 61.8\%, demonstrating the importance of capturing invariant representations for cross-domain transfer. Finally, incorporating \emph{Policy Generation}, where a policy generator guided by our reward function adaptively selects intermediate domains, leads to a substantial performance boost, achieving 92.9\% accuracy. 

These results confirm that each module contributes positively to the final performance. Feature disentanglement provides a solid foundation by extracting transferable representations, while policy generation further enhances adaptation by avoiding suboptimal or noisy intermediate domains. The combination of all components yields the best results, highlighting the necessity of integrating both disentanglement and policy-driven domain selection for effective gradual domain adaptation.

% \begin{wraptable}{r}{3cm}
% \caption{\textbf{Ablation Study for the number of intermediate domain pool}}
% \begin{center}
% \begin{tabular}{c|cc}
%  \toprule
% % \hline
% \textbf{K} &  \textbf{Accuracy}  \\
% \midrule
% 2 & 92.8\\
% 3 & 93.2\\
% 4 & 93.4\\
% 5 & 93.8\\
% 6 & 94.1\\
% 7 & 93.5\\
% 8 & 93.2\\
% \bottomrule
% \end{tabular}
% \label{table:inter}
% \end{center}
% \end{wraptable}

\section{Conclusion}
\label{sec:conclusion}

In this work, we propose a reinforcement-learning based framework for \emph{Gradual Domain Adaptation} (GDA) that jointly learns (i) an effective transfer path/schedule over intermediate domains and (ii) a target-adapted model without relying on target labels. Our method dynamically selects intermediate domains using a label-free surrogate reward and a continuous self-training mechanism, and incorporates a theoretically motivated optimal path-length prior to avoid overly sparse or overly dense transfer paths. In addition, feature disentanglement helps separate domain-invariant and domain-specific factors, improving both the accuracy and stability of domain-shift estimation. Extensive experiments on benchmark and real-world datasets demonstrate that our approach consistently outperforms existing GDA baselines across both classification and regression tasks.

{We also discuss practical deployment in streaming IoT environments, where data often arrives continuously without clear domain boundaries. Although our formulation uses a candidate pool of intermediate domains, such a pool can be constructed online via standard discretization techniques (e.g., sliding windows, online change-point detection, or online clustering) to form pseudo-domains, and maintained with a simple FIFO buffer. The learned policy can then select the next adaptation step from this buffer, enabling robust path-aware adaptation even when domain boundaries are ambiguous.}

For future work, we plan to extend our framework to more dynamic and multimodal settings, including vision--language data, time series, and multi-sensor streams, and to develop fully online variants that handle both abrupt and recurring shifts. We will also explore more adaptive reward designs (e.g., incorporating uncertainty and cross-view agreement) and pursue resource-aware training strategies to better fit constrained deployment scenarios. More broadly, we view transfer-path learning as a key objective in gradual domain adaptation. By coupling RL-based path selection with theoretical priors and continuous self-training, our method supports robust, generalizable GDA in real non-stationary environments and provides a foundation for future path-aware adaptation research.

\section*{Acknowledgements}
This work is supported in part by the Natural Science Foundation of China (Grant 62371270), the Shenzhen Ubiquitous Data Enabling Key Lab under Grant ZDSYS20220527171406015, and by the Tsinghua Shenzhen International Graduate School-Shenzhen Pengrui Endowed Professorship Scheme of Shenzhen Pengrui Foundation.

\bibliographystyle{IEEEtran}
\bibliography{mybibfile}

% {\appendix[Proof of the Zonklar Equations]
% Use $\backslash${\tt{appendix}} if you have a single appendix:
% Do not use $\backslash${\tt{section}} anymore after $\backslash${\tt{appendix}}, only $\backslash${\tt{section*}}.
% If you have multiple appendixes use $\backslash${\tt{appendices}} then use $\backslash${\tt{section}} to start each appendix.
% You must declare a $\backslash${\tt{section}} before using any $\backslash${\tt{subsection}} or using $\backslash${\tt{label}} ($\backslash${\tt{appendices}} by itself
%  starts a section numbered zero.)}


\newpage

\begin{IEEEbiography}[{\includegraphics[width=1in,height=1.25in,clip,keepaspectratio]{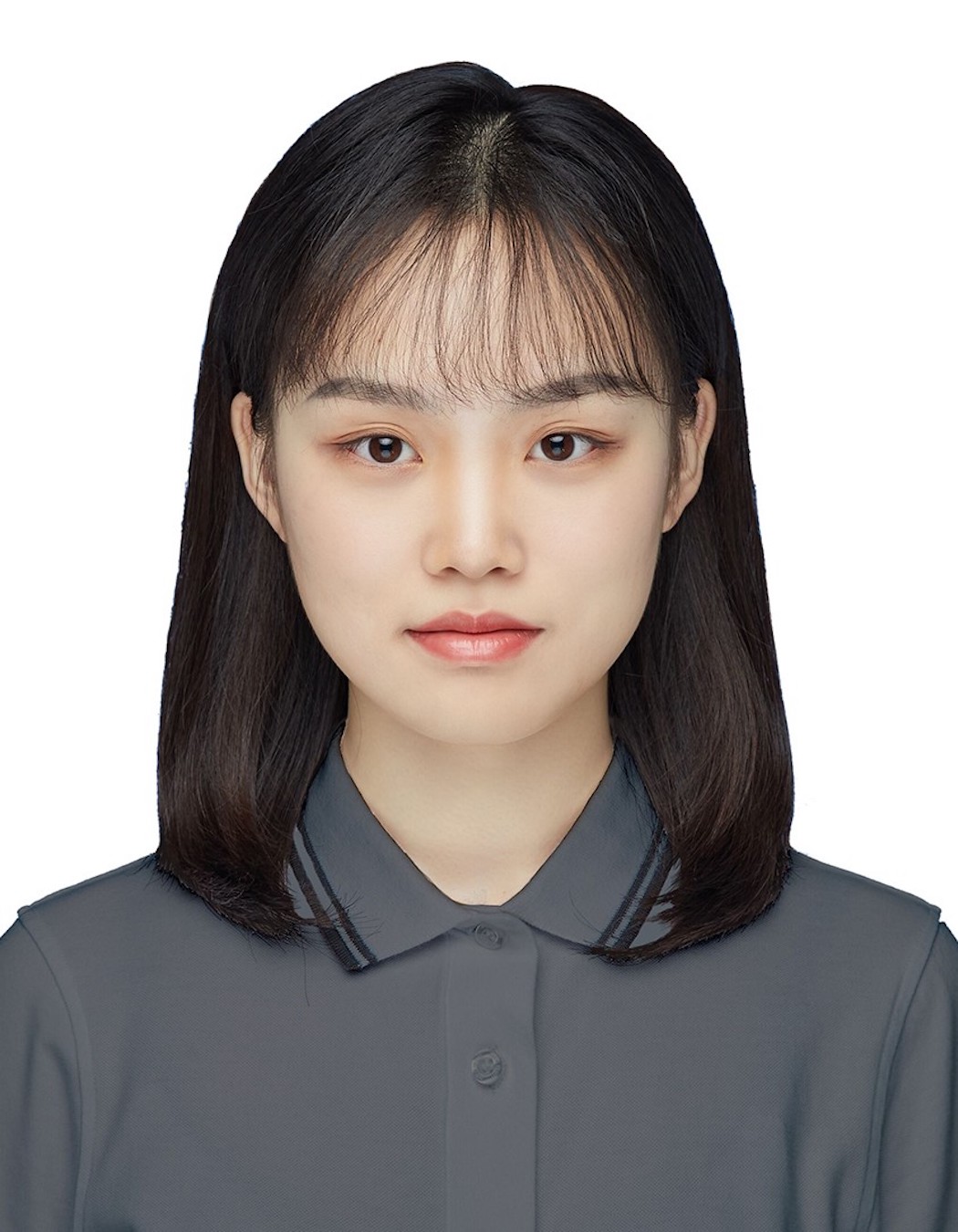}}]{Hanbing Liu}
received the bachelor's degree from Beijing University of Posts and Telecommunications, Beijing, China, in 2021. She is currently pursuing the Ph.D. degree in data science and information technology at Tsinghua University, Beijing, China. Her research interests include continual learning, transfer learning, domain adaptation, and large language models.
\end{IEEEbiography}

\begin{IEEEbiography}[{\includegraphics[width=1in,height=1.25in,clip,keepaspectratio]{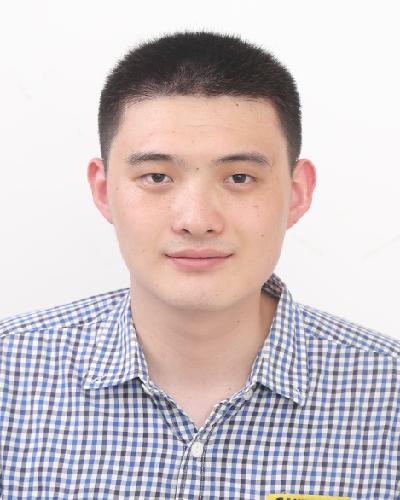}}]{Huaze Tang} (Graduate Student Member, IEEE) received the B.S. degree in communication engineering from Southeast University, Nanjing, China, in 2021. He is currently working toward the Ph.D. degree in data science and information technology with the Smart Sensing and Robotics (SSR) group, Tsinghua University, Beijing, China. His research interests include signal processing with deep learning, reinforcement learning, and large language models.
\end{IEEEbiography}

\begin{IEEEbiography}[{\includegraphics[width=1in,height=1.25in,clip,keepaspectratio]{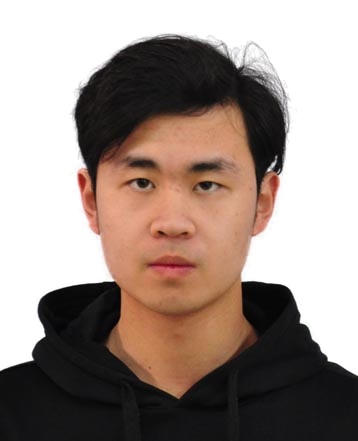}}]{Yansong Du} is currently pursuing the Ph.D. degree at Tsinghua University. His research interests include computational photography, computational imaging, 3D sensing and depth imaging, multimodal learning, and large language models, with a particular focus on learning-based methods for visual perception and multimodal understanding.
\end{IEEEbiography}

\begin{IEEEbiography}[{\includegraphics[width=1in,height=1.25in,clip,keepaspectratio]{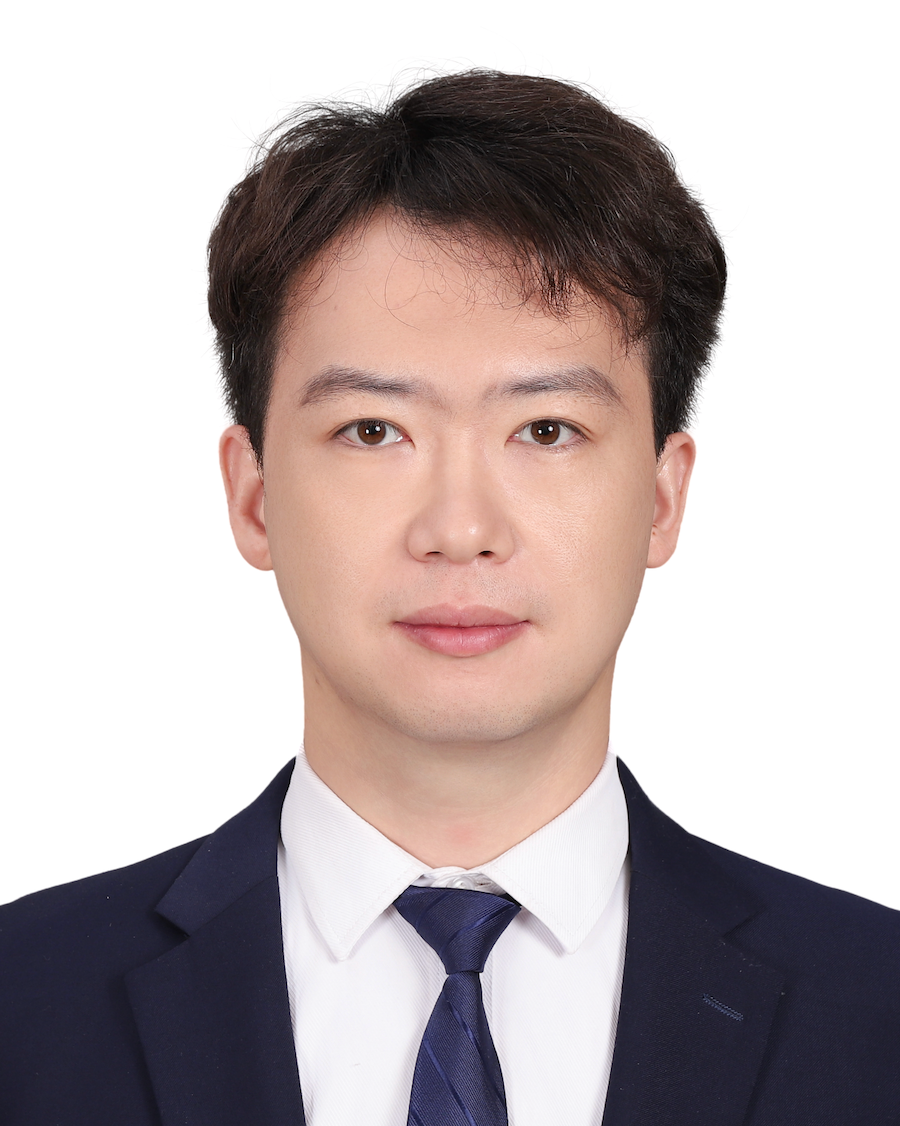}}]{Xun Guan} (Member, IEEE) received the B.Eng. degree from Huazhong University of Science and Technology, China, in 2012, and the Ph.D. degree in information engineering from The Chinese University of Hong Kong, Hong Kong, China, in 2016. From 2017 to 2022, he was a post-doctoral fellow and then a research scientist with the Center for Optics, Photonics and Lasers, Université Laval, Quebec, Canada. He is currently an Associate Professor with Tsinghua Shenzhen International Graduate School, Tsinghua University, China. His research interests include optical communications, optical sensing, and signal processing in photonics and optics.
\end{IEEEbiography}

\begin{IEEEbiography}[{\includegraphics[width=1in,height=1.25in,clip,keepaspectratio]{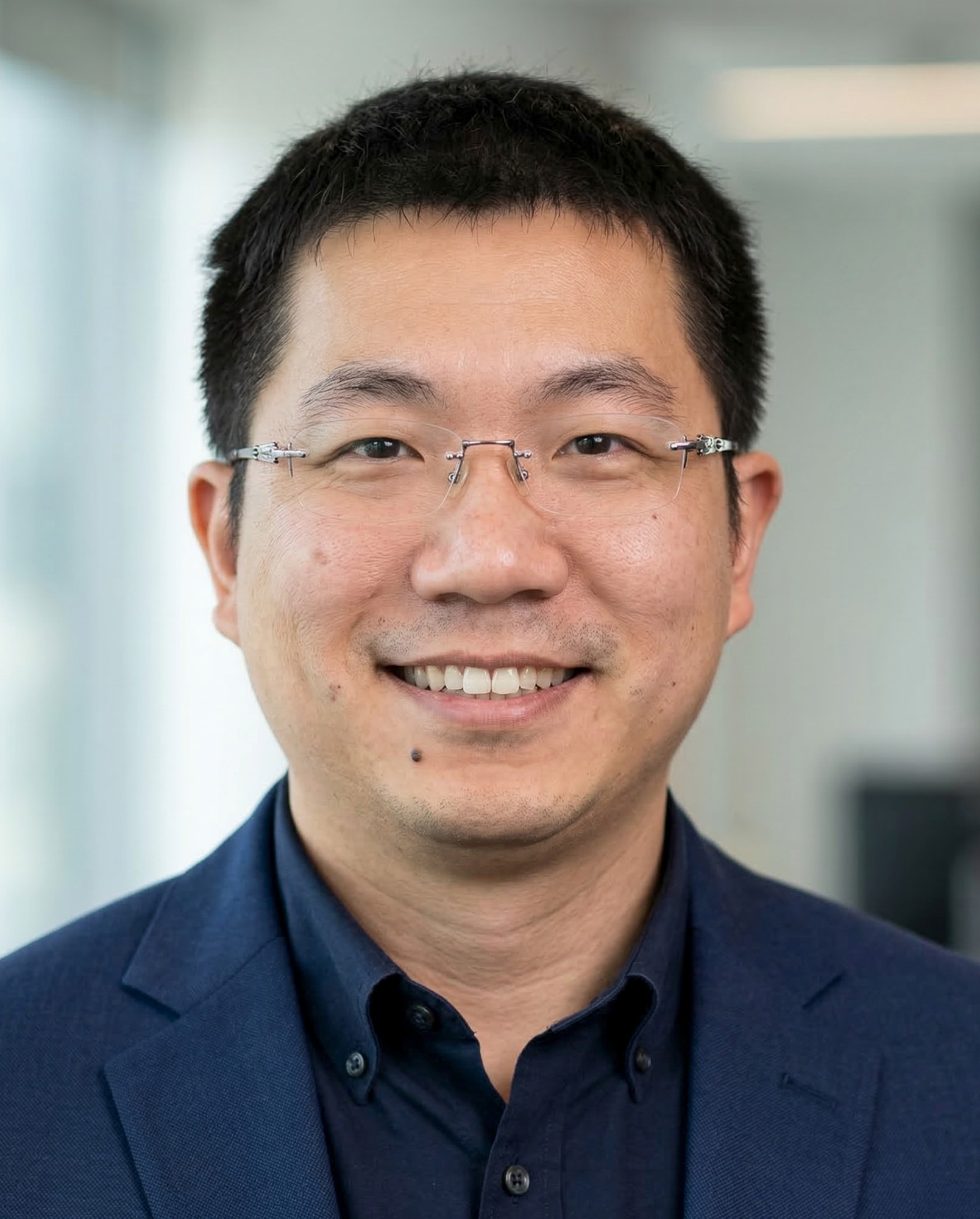}}]{Yang Cao}
(Senior Member, IEEE) is an Associate Professor at the Institute of Science Tokyo, where he leads the Trustworthy Data Science and AI (TDSAI) Lab. His research centers on a fundamental question: how can we build AI systems that are not only powerful, but also trustworthy? He and his team develop foundations and systems for improving the privacy, security, and reliability of modern AI and data-driven technologies, with a focus on large language models, agentic AI systems, federated learning, and emerging data infrastructures such as vector databases and data markets. By connecting machine learning, data systems, and security, his work aims to make trustworthy AI both principled and practical.

He received his Ph.D. from Kyoto University and has held positions at Emory University, Kyoto University, and Hokkaido University, as well as a visiting researcher role at Meta. His work has been published in leading venues and recognized by awards including the IEEE Computer Society Japan Young Author Award, the DBSJ Kambayashi Young Researcher Award, and multiple Best/Outstanding Paper Awards. He also serves the research community as an Associate Editor and Program Committee member for major journals and conferences such as VLDB, SIGMOD, KDD, ACM CCS and IEEE TDSC.
\end{IEEEbiography}

\begin{IEEEbiography}[{\includegraphics[width=1in,height=1.25in,clip,keepaspectratio]{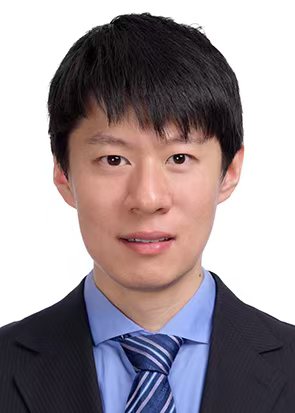}}]{Xuan Zhang} (Senior Member, IEEE) received the B.Eng. degree in Automation from Tsinghua University in 2011, and the Ph.D. degree in Control and Electrical Engineering from the University of Oxford in 2015. From 2015 to 2018, he was a Post-Doctoral Fellow with the School of Engineering and Applied Sciences and the Harvard Center for Green Buildings and Cities, Harvard University. Since March 2018, he has been with the Tsinghua Shenzhen International Graduate School, Tsinghua University, where he is currently an Associate Professor with the Smart Grid and Renewable Energy Laboratory. His current research interests include the control and optimization for cyber-physical systems (such as smart grids, smart buildings, and energy Internet), control system structure (re)design, and learning-based control. He is the recipient of Best Conference Paper in 2019 and 2021 IEEE Power \& Energy Society General Meeting.
\end{IEEEbiography}

\begin{IEEEbiography}[{\includegraphics[width=1in,height=1.25in,clip,keepaspectratio]{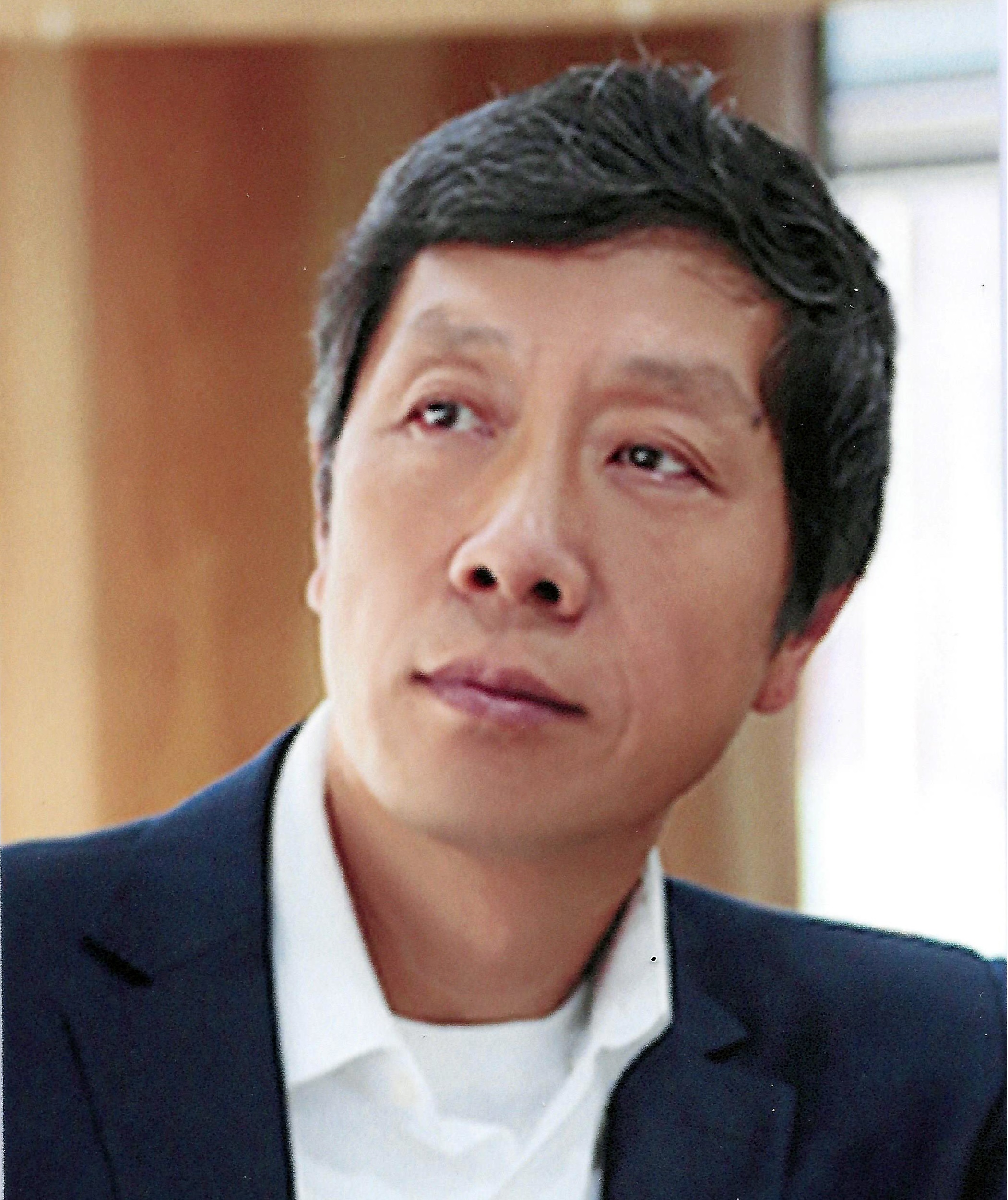}}]{Jian Song} (Fellow, IEEE) received the B.Eng. and Ph.D. degrees in electrical engineering from Tsinghua University, Beijing, China, in 1990 and 1995, respectively. He is currently the Director of the DTV National Engineering Laboratory of China, Beijing. He has been working in quite different areas, including fiberoptic, satellite, and wireless communications, as well as the power-line communications. He holds two U.S. and more than 80 Chinese patents. He has published more than 300 peer-reviewed journal and conference papers and co-authored several books in the aforementioned areas. His current research interest is in the area of digital TV broadcasting, network convergence, and visible light communication networks. He is also a fellow of IET, Chinese Institute of Electronics, and Chinese Institute of Communications. He won several awards both international and domestic.
\end{IEEEbiography}

\begin{IEEEbiography}[{\includegraphics[width=1in,height=1.25in,clip,keepaspectratio]{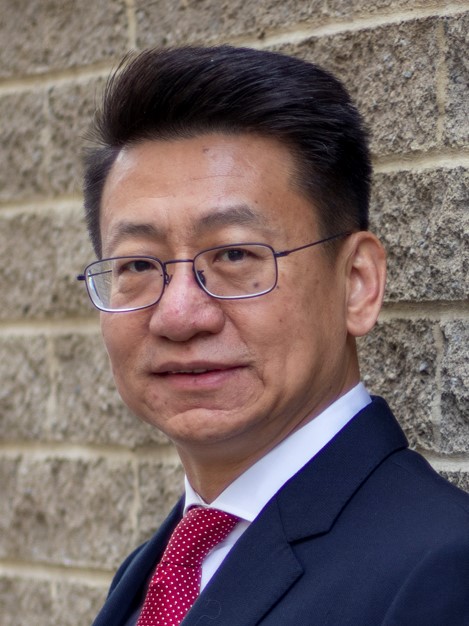}}]{Xiao-Ping Zhang} (Fellow, IEEE) received B.S. and Ph.D. degrees from Tsinghua University, in 1992 and 1996, respectively, both in Electronic Engineering. He holds an MBA in Finance, Economics and Entrepreneurship with Honors from the University of Chicago Booth School of Business, Chicago, IL. 

He is Penrui Chair Professor at Tsinghua Shenzhen International Graduate School (SIGS), Tsinghua University. He was the founding Dean of Institute of Data and Information (iDI) at Tsinghua SIGS and Chair Professor at Tsinghua-Berkeley Shenzhen Institute (TBSI). He had been with the Department of Electrical, Computer and Biomedical Engineering, Toronto Metropolitan University (Formerly Ryerson University), Toronto, ON, Canada, as a Professor and the Director of the Communication and Signal Processing Applications Laboratory (CASPAL), and has served as the Program Director of Graduate Studies. His research interests include sensor networks and IoT, machine learning/AI/robotics, image and multimedia content analysis, statistical signal processing, and applications in big data, finance, and marketing.

Dr. Zhang is Fellow of the Canadian Academy of Engineering, Fellow of the Engineering Institute of Canada, Fellow of the IEEE, a registered Professional Engineer in Ontario, Canada, and a member of Beta Gamma Sigma Honor Society. He is the general Co-Chair for the IEEE International Conference on Acoustics, Speech, and Signal Processing, 2021. He is the general co-chair for 2017 GlobalSIP Symposium on Signal and Information Processing for Finance and Business, and the general co-chair for 2019 GlobalSIP Symposium on Signal, Information Processing and AI for Finance and Business. He was an elected Member of the ICME steering committee. He is the general chair for ICME2024 and BioCAS2023. He is Senior Editor for IEEE Signal Processing Magazine. He was Editor-in-Chief for the IEEE JOURNAL OF SELECTED TOPICS IN SIGNAL PROCESSING. He was Senior Area Editor for the IEEE TRANSACTIONS ON IMAGE PROCESSING and the IEEE TRANSACTIONS ON SIGNAL PROCESSING. He was Associate Editor for the IEEE TRANSACTIONS ON IMAGE PROCESSING, the IEEE TRANSACTIONS ON MULTIMEDIA, the IEEE TRANSACTIONS ON CIRCUITS AND SYSTEMS FOR VIDEO TECHNOLOGY, the IEEE TRANSACTIONS ON SIGNAL PROCESSING, and the IEEE SIGNAL PROCESSING LETTERS. He was selected as IEEE Distinguished Lecturer by the IEEE Signal Processing Society and by the IEEE Circuits and Systems Society. He is Vice President of IEEE Signal Processing Society.  
\end{IEEEbiography}


\begin{IEEEbiography}[{\includegraphics[width=1in,height=1.25in,clip,keepaspectratio]{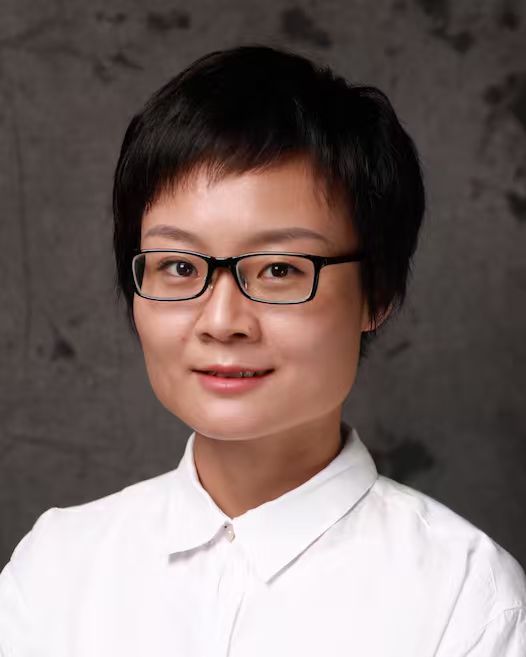}}]{Yang Li} (Member, IEEE) received her bachelor’s degree in computer science and mathematics from Smith College in 2011, and her Ph.D. degree in computer science from Stanford University in 2017. She worked at the Tsinghua-Berkeley Shenzhen Institute and the Tsinghua Shenzhen International Graduate School from 2017 to 2026. She is currently an Associate Professor in the School of Artificial Intelligence at the Chinese University of Hong Kong, Shenzhen. She is currently an Associate Professor in the School of Artificial Intelligence at the Chinese University of Hong Kong, Shenzhen. Her research focuses on enhancing the adaptability, scalability, and interpretability of machine learning systems through theory-grounded and geometry-aware principles. Specifically, her recent work centers on transferability quantification in transfer learning and its applications across interdisciplinary domains. As first or corresponding author, she has published over 40 papers in prominent international venues, including CVPR, NeurIPS, AAAI, IEEE TNNLS, and IEEE JSTSP. As Principal Investigator, she leads two projects funded by the National Natural Science Foundation of China. She serves as a member of the Image, Video, and Multidimensional Signal Processing (IVMSP) Technical Committee of the IEEE Signal Processing Society, and a publicity editor of IEEE Journal of Special Topics on Signal Processing.
\end{IEEEbiography}

\vfill

\end{document}